\documentclass[letterpaper]{article} \usepackage[preprint]{aaai2027} \pdfminorversion=7 \usepackage[hyphens]{url}  \usepackage{graphicx}  \def\UrlFont{\rm}  \usepackage{natbib}  \usepackage{caption}   \usepackage{algorithm}
\usepackage{algorithmic}
\usepackage{booktabs}
\usepackage{amsmath}
\usepackage{amssymb}
\usepackage[table]{xcolor}
\usepackage{multirow}

\usepackage{newfloat}
\usepackage{listings}
\DeclareCaptionStyle{ruled}{labelfont=normalfont,labelsep=colon,strut=off} 
\floatstyle{ruled}
\newfloat{listing}{tb}{lst}{}
\floatname{listing}{Listing}

\usepackage{booktabs}

\definecolor{citegreen}{HTML}{468e5e}
\definecolor{sakiblue}{HTML}{7799CC}
\usepackage[colorlinks=true, citecolor=citegreen, urlcolor=blue, linkcolor=red]{hyperref}
\nocopyright

 \par
\def\eg{\emph{e.g.}}
\def\ie{\emph{i.e.}}
\def\cf{\emph{c.f.}}
\def\etc{\emph{etc}}
\def\vs{\emph{vs.}}
\def\wrt{w.r.t.}
\def\etal{\emph{et al.}}
\def\methodname{SAKI}
\newcommand{\sakiicon}{\texorpdfstring{\raisebox{-0.35em}{\includegraphics[height=1.45em]{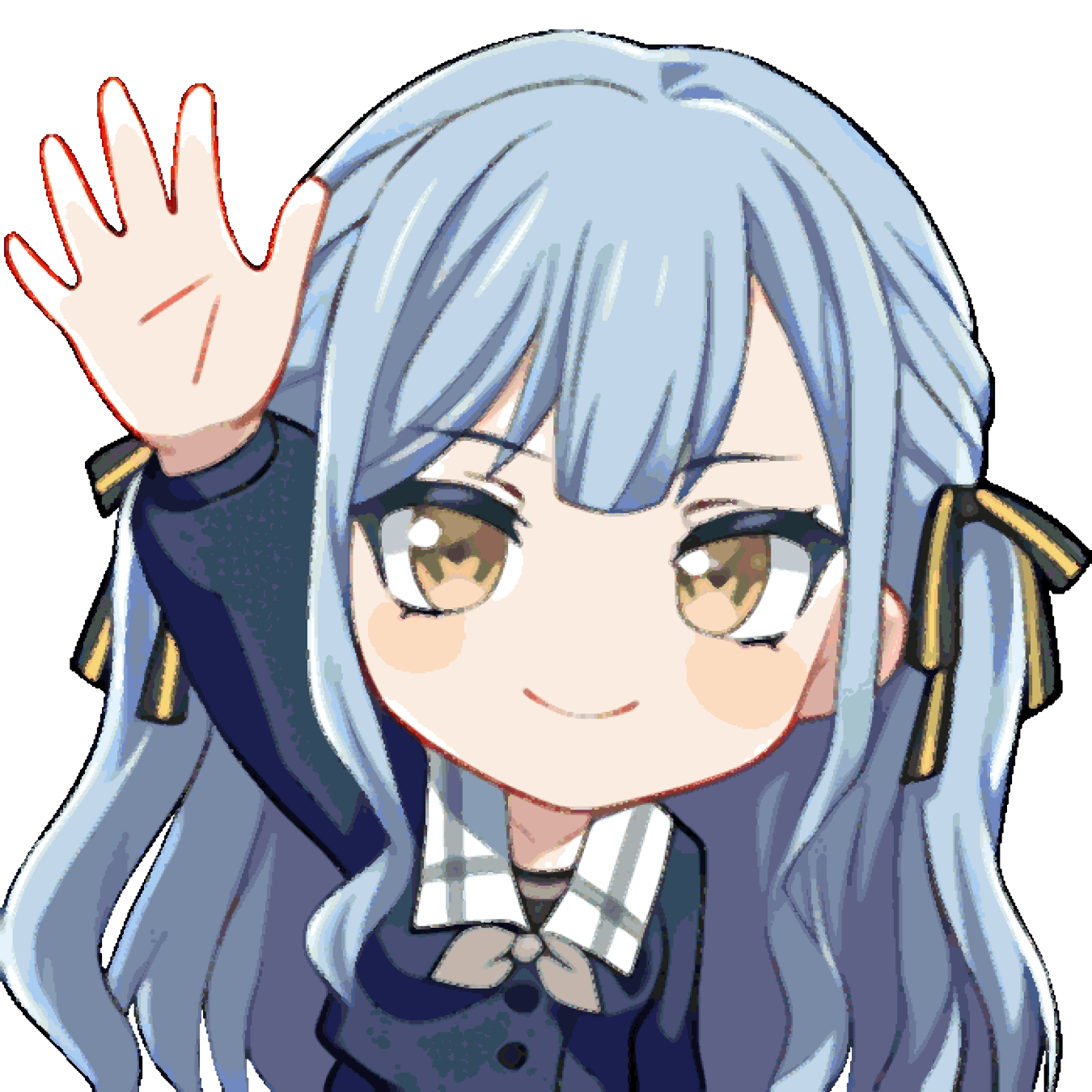}}}{}}

\title{\,\sakiicon\,\textcolor{sakiblue}{SAKI}: Semantic-Aware Mask Distillation\\for Open-Vocabulary Dense Perception}
\author {
    Ruosen Liao\textsuperscript{\rm 1,\rm 2}\equalcontrib,
    Shuo Jin\textsuperscript{\rm 1, \rm 2}\equalcontrib,
    Siyue Yu\textsuperscript{\rm 1},
    Bingfeng Zhang\textsuperscript{\rm 3},
    Jimin Xiao\textsuperscript{\rm 1}\corresponding
}
\affiliations {
    \textsuperscript{\rm 1}Xi'an Jiaotong-Liverpool University\\
    \textsuperscript{\rm 2}University of Liverpool\\
    \textsuperscript{\rm 3}China University of Petroleum\\
}

\begin{document}
\maketitle

\begin{abstract}
Open-vocabulary dense perception tasks, including semantic segmentation and object detection, have been advanced by the success of vision-language models like CLIP.
A prominent strategy to enhance fine-grained visual representations in this context is to apply self-distillation to the CLIP image encoder.
However, existing self-distillation approaches often rely on randomly cropped regions to fine-tune the backbone model, which disrupts the object-centric semantic structure. This limitation weakens the model's ability to preserve consistent object semantics and thereby constrains its performance on dense perception tasks. In this paper, we address this limitation by introducing \textcolor{sakiblue}{\textbf{S}}emantic-\textcolor{sakiblue}{\textbf{A}}ware mas\textcolor{sakiblue}{\textbf{K}} d\textcolor{sakiblue}{\textbf{I}}stillation (\textcolor{sakiblue}{\methodname}), an unsupervised framework to fine-tune the CLIP image encoder with explicit object-level semantic optimization. Our approach leverages a vision foundation model (VFM) to generate semantic-aware region masks, which optimizes the dense features for object consistency through intra-region distillation from both CLIP and VFM representations.
Moreover, a region-wise relational distillation is introduced to enforce semantic coherence within regions and clear separation across them, yielding dense visual representations with well-structured object-level semantics.
Extensive experiments demonstrate that \methodname~achieves new state-of-the-art performance across multiple open-vocabulary dense perception tasks. Code will be available at~\href{https://github.com/Rossssson/SAKI}{SAKI}. 
\end{abstract}

{\centering
\textit{Dedicate to `Oblivionis' Togawa Sakiko.}\par}

\section{Introduction}
\label{sec:intro}
Dense perception tasks, such as object detection~\cite{DBLP:conf/nips/RenHGS15} and semantic segmentation~\cite{DBLP:conf/cvpr/ChengMSKG22, DBLP:journals/pami/ChenPKMY18, DBLP:journals/ijcv/ZhaoZPLWSZ26}, seek to partition and interpret pixel-level visual content into coherent semantic groups~\cite{11120362}. They have been extensively studied, providing fundamental benchmarks to evaluate the quality of fine-grained feature representations.

Recent advancements of Vision-Language Models (VLM)~\cite{DBLP:conf/icml/RadfordKHRGASAM21, DBLP:conf/icml/JiaYXCPPLSLD21}, such as CLIP~\cite{DBLP:conf/icml/RadfordKHRGASAM21}, have extended dense perception tasks to open-vocabulary scenarios, where the model is required to recognize arbitrary categories driven by natural text prompts~\cite{Zhao_2026_CVPR}. While CLIP~\cite{DBLP:conf/icml/RadfordKHRGASAM21} has demonstrated strong generalization through its global image representation, its performance on open-vocabulary dense perception tasks remains limited due to the lack of local discriminability from image patch tokens~\cite{DBLP:conf/cvpr/WangCLKCT25}. To address this, \citet{DBLP:conf/iclr/WuZX0L0L24} introduced a self-distillation framework that transfers vision-language alignment from the [CLS] representation to dense local features based on image crops. \citet{qiu2025refining}~further proposed a spatial correlation distillation framework to enhance the discriminative ability of CLIP's visual features from the visual-centric perspective.

\begin{figure*}[t]
    \centering
    \includegraphics[width=0.8\linewidth]{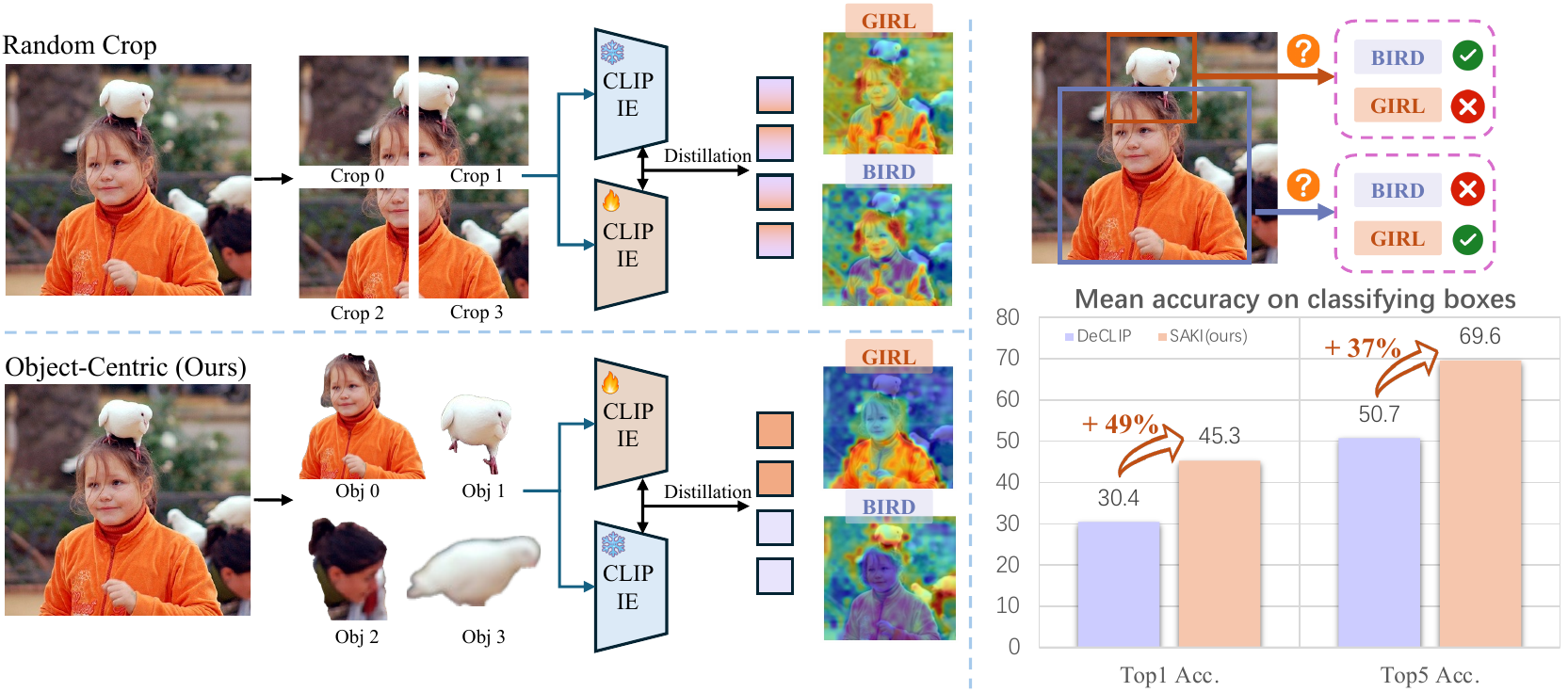}
    \caption{Pipeline visualization of random crop~\cite{DBLP:conf/iclr/WuZX0L0L24,DBLP:conf/cvpr/WangCLKCT25} and our object-centric cluster. Our method yields a better visual-text alignment across different classes and achieves significant improvements on the box classification.}
    \label{fig:intro}
\end{figure*}

Though self-distillation paradigm facilitates transferring visual-text alignment from global image representations to local dense features, its reliance on random patch partitioning breaks the inherent object-level semantic structure. 
To shed light on the \textit{object-level} concept, we utilize the object-centric crop image for distillation, and compare its feature activation with random crops. As illustrated in Fig.~\ref{fig:intro}, the left upper panel shows the distillation part of DeCLIP~\cite{DBLP:conf/cvpr/WangCLKCT25}, which overlooks the object-level structural constraints during distillation and fails to generate spatially coherent activations. Therefore, its feature activation for the concept \textsc{`GIRL'} spreads diffusely across the entire feature map without respecting the object boundary, and the activation for small objects, such as the concept \textsc{`BIRD'}, is wrongly localized to adjacent regions. 
Such visual-text misalignment and spatial ambiguity ultimately hinder the self-distillation models~\cite{DBLP:conf/iclr/WuZX0L0L24,DBLP:conf/cvpr/WangCLKCT25} to perform precise open-vocabulary dense perception. In contrast, our object-centric distillation presents more precise feature activation on corresponding concepts as shown in the left lower panel of Fig.~\ref{fig:intro}. This improved object-level representation further obtains substantially higher classification accuracy on cropped region boxes as shown in the right panel of Fig.~\ref{fig:intro}. 
Hence, it's essential to emphasize \textit{object-level} semantics during the knowledge transfer from region-level [CLS] representations to local dense features within the CLIP image encoder.

To this end, we propose a novel unsupervised framework through \textbf{S}emantic \textbf{A}ware mas\textbf{K} d\textbf{I}stillation, termed~\methodname, to fine-tune the CLIP image encoder in an object-centric manner without relying on extra annotations. 
CLIP’s dense visual features often exhibit fragmented semantics, limiting their ability to represent object-centric structures. Recent self-supervised Vision Foundation Models (VFMs), such as DINO series~\cite{DBLP:journals/tmlr/OquabDMVSKFHMEA24, simeoni2025dinov3}, have demonstrated emergent object-discovery capabilities~\cite{wang2023tokencut,simeoni2021localizing}, producing representations that naturally align with object-level semantics. Given this property,~\methodname~leverages VFM features to uncover object-centric regions via unsupervised clustering. By incorporating these object-centric regions, SAKI employs an intra-region distillation that explicitly preserves the inherent structure of the input image. Particularly, it transfers the visual-text alignment from global representations to local dense features via self-distillation in CLIP image encoder.

Meanwhile, VFMs exhibit strong spatial coherence among patch tokens of the same semantic entity, which preserve clear object boundaries~\cite{DBLP:conf/iccv/CaronTMJMBJ21} and act as an essential property for dense perception tasks. In contrast, CLIP’s dense feature often lacks such semantical spatial consistency~\cite{DBLP:conf/iclr/WuZX0L0L24, DBLP:conf/cvpr/WangCLKCT25, DBLP:conf/eccv/LanCKWFZ24a}, 
which causes patch tokens that belong to a unified semantic concept to appear fragmented in the feature space.
Motivated by this, we further design a region-wise relational distillation to guide CLIP image encoder in explicitly modeling the semantic relations.
Specifically, it encourages the CLIP dense features to maintain consistency among patches from the same semantic concept while distinguishing those across different concepts, by aligning their patch-wise relational structure with that of the VFM. This region-wise relational distillation guides the model to produce semantically coherent and discriminative dense representations.
Our region-wise relational distillation constrains semantic coherence among relevant semantic concepts and enhances discrimination over irrelevant ones. It also helps~\methodname~effectively strengthen the visual–text alignment between semantic concepts and their corresponding objects. These learning objectives mutually contribute to object-centric feature representation, enabling SAKI to excel at open-vocabulary dense perception tasks.
Our contributions are concluded as follows:

\begin{itemize}
    \item We propose \methodname, a novel framework to enhance CLIP image encoder by explicitly integrating object-centric semantic structures into its dense features to improve performance on dense perception tasks.
    \item We design a semantic-aware, region-based learning objective that combines intra-region distillation and region-wise relational distillation, enabling \methodname~to effectively capture object-centric semantics of dense features.
    \item Extensive experiments on a variety of open-vocabulary dense perception benchmarks, including object detection and semantic segmentation, demonstrate that \methodname~consistently achieves state-of-the-art (SOTA) performance without requiring additional labeled data. 
\end{itemize}

\section{Related Works}
\label{sup:related works}
\subsection{Open-Vocabulary Dense Perception}

Open-vocabulary dense perception~\cite{Jin_2026_CVPR} aims to detect or segment arbitrary objects by harnessing the zero-shot ability of VLMs~\cite{DBLP:conf/icml/RadfordKHRGASAM21, DBLP:journals/corr/abs-2303-15389,li2021align,DBLP:conf/icml/JiaYXCPPLSLD21, li2025class}. Existing methods are categorized into various paradigms, including transfer learning~\cite{cho2024cat,maskclip,ovsegmentor,zegclip}, zero-shot setting~\cite{SFP,DBLP:conf/eccv/LanCKWFZ24a,wang2023sclip,shao2024explore,hajimiri2024pay,lan2024clearclip}, and knowledge distillation~\cite{naeem2023silc,DBLP:conf/iclr/WuZX0L0L24,DBLP:conf/cvpr/WangCLKCT25,li2024unbiased,qiu2025refining}. 

The transfer learning paradigm follows an annotation-supervised training paradigm to transfer VLM's zero-shot ability to dense perception models. Some methods~\cite{ovsegmentor,liu2024open,yu2023convolutions} decouple the open-vocabulary dense perception into mask\&box proposal generation and proposal classification. They first generate a series of mask\&box proposals~\cite{DBLP:conf/iccv/KirillovMRMRGXW23,DBLP:conf/cvpr/ChengMSKG22} and then utilize VLMs for classification. In addition, some methods~\cite{cho2024cat,xie2024sed,DBLP:conf/cvpr/WuZZL23} utilize the image encoder of VLMs as a feature extractor and train lightweight task-specific components exclusively. These methods have become mainstream in open-vocabulary dense perception due to their broad applicability. However, these methods require fine-tuning VLMs on annotated datasets, which increases training costs and weakens the generalization ability.

The zero-shot paradigm directly calculates the cosine similarity between text embeddings and image patch embeddings to generate the segmentation map. Most methods~\cite{hajimiri2024pay,wang2023sclip,shao2024explore} exploit self-attention variants for a better dense feature representation, while other methods~\cite{zhang2024corrclip,DBLP:conf/cvpr/0001JH0H25,shi2024harnessing} utilize VFMs~\cite{diffusion,DBLP:conf/iccv/CaronTMJMBJ21,DBLP:journals/tmlr/OquabDMVSKFHMEA24} to enhance the feature affinity. In addition, the knowledge distillation paradigm aims to enhance dense feature representations through model distillation. For example, CLIPSelf~\cite{DBLP:conf/iclr/WuZX0L0L24} uses cropped images for semantic alignment, while MaskEmbed~\cite{maskfeat} employs masked patch embeddings for feature reconstruction. Moreover, the recent method DeCLIP~\cite{DBLP:conf/cvpr/WangCLKCT25} proposes using VFMs to enhance feature affinity. However, these distillation approaches rely on the random patch partitioning for semantic alignment, which limits the preservation of inherent object-centric semantics. In contrast, we align the global semantics with the internal object semantics, which enhances CLIP's perception ability for object-centric regions.

\subsection{Vision Foundation Model}
Learning task-agnostic visual representations has become a central paradigm in computer vision~\cite{DBLP:journals/corr/abs-2108-07258}, aiming to develop pretrained models whose features can be readily adapted to diverse downstream tasks at both image~\cite{liao2026head} and pixel levels~\cite{liao6302469edam}. With the emergence of vision backbones~\cite{DBLP:conf/iclr/DosovitskiyB0WZ21, DBLP:conf/cvpr/HeZRS16} and large-scale datasets~\cite{DBLP:journals/ijcv/RussakovskyDSKS15, DBLP:journals/tmlr/OquabDMVSKFHMEA24}, self-supervised learning~\cite{DBLP:conf/cvpr/He0WXG20, DBLP:conf/cvpr/HeCXLDG22, DBLP:journals/corr/abs-2203-14415} has revealed its potential to serve as an approach for general-purpose visual understanding. Especially, DINO series~\cite{DBLP:conf/iccv/CaronTMJMBJ21, DBLP:journals/tmlr/OquabDMVSKFHMEA24, simeoni2025dinov3} show a promising capability to capture rich and transferable representations at both the image and patch level without extra supervision signal. Another alternative of VFMs is Segment Anything Model (SAM) series~\cite{DBLP:conf/iccv/KirillovMRMRGXW23}, which demonstrates strong zero-shot, class-agnostic segmentation ability based on given interacted prompts. However, these fine-grained features are not aligned with text representations and cannot be directly employed for open-vocabulary perception tasks.

\subsection{Incorporating VFM in VLM}
Leveraging VFM to enrich the discrimination of VLM's dense feature has been proven to enhance open-vocabulary dense perception.
Recent efforts generally follow three main directions.
\textbf{(1) Training-free post-processing on CLIP features.} Lan~\etal\cite{DBLP:conf/eccv/LanCKWFZ24a} integrates DINO~\cite{DBLP:conf/iccv/CaronTMJMBJ21} features with value feature from the last attention layer of CLIP~\cite{DBLP:conf/icml/RadfordKHRGASAM21} while Kim~\etal\cite{DBLP:conf/cvpr/0001JH0H25} enhance CLIP’s ability to capture intra-object contextual coherence by aligning the spectral graphs of VFMs and CLIP. Although these training-free approaches yield notable performance improvements, they rely on per-sample post-processing and do not optimize the CLIP backbone itself for stronger object-level understanding, thus leaving its dense feature representation fundamentally unchanged.
(2) \textbf{Fine-tuning CLIP with semantic cues from VFMs.} Shin~\etal\cite{DBLP:conf/nips/ShinKHCASK24} utilize masks derived from VFMs to fine-tune CLIP via image–mask similarity supervision, whereas Wang~\etal\cite{DBLP:conf/cvpr/WangCLKCT25} transfer feature relational structures from VFMs to the CLIP image encoder to improve the spatial consistency and semantic granularity of its dense representations. 
However, these approaches mainly align patch-wise feature correlations with VFM representations, without explicitly modeling token relations at the object level. In particular, they do not distinguish whether tokens belong to the same object concept or different ones as implied by VFMs. Consequently, the learned dense features may still lack coherent object-centric grouping, resulting in suboptimal object-level semantic understanding.
(3) \textbf{Employ language supervision for VFM.}
Talk2DINO~\cite{barsellotti2025talking} learns a mapping layer between text embedding of CLIP~\cite{DBLP:conf/icml/RadfordKHRGASAM21} and visual embedding of DINO to provide VFM with language properties. And \texttt{dino.txt}~\cite{jose2025dinov2} learns a complete text encoder from scratch to align with the visual embedding of DINO. However, this learning paradigm requires costly training on labeled datasets, making it a less computationally efficient paradigm.

\begin{figure*}[!t]
    \centering
    \includegraphics[width=0.92\linewidth]{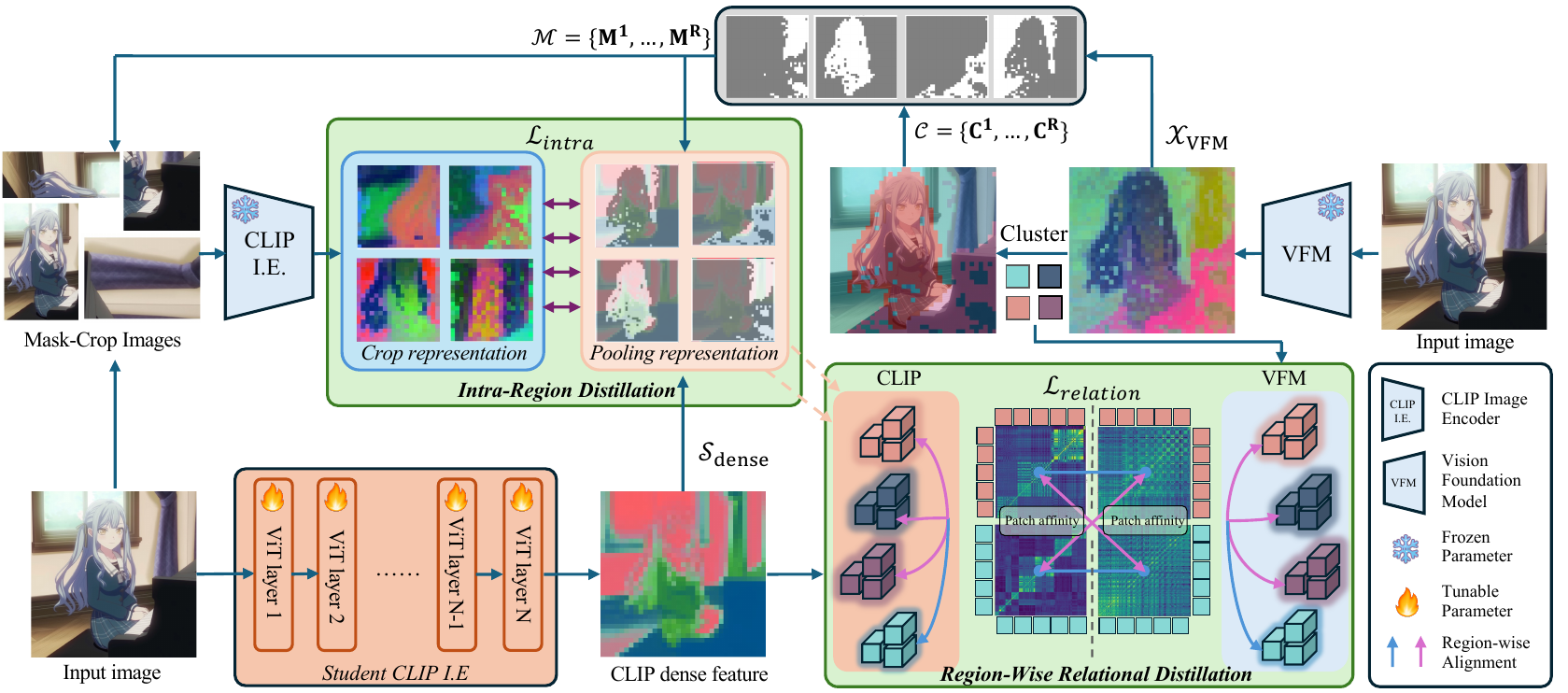}
    \caption{\textbf{Overview of \methodname}.~SAKI uses VFM-derived semantic-aware masks to fine-tune CLIP with two objectives: \textbf{Intra-Region Distillation} and \textbf{Region-wise Relational Distillation}. \textcolor[HTML]{8ed076}{\textbf{Green}} parts are the proposed distillation modules.}
    \label{fig:pipline}
\end{figure*}

\section{Methodology}\label{sec:methodology}
We first revisit self-distillation for CLIP image encoders and its limitation in capturing \textit{object-centric} dense semantics (Sec.~\ref{sec:background}). To address this issue, we introduce our proposed framework~\methodname~in Sec.~\ref{sec:method}. Our framework is shown in Fig.~\ref{fig:pipline}, comprising three key components: (1) semantic-aware mask generation guided by VFMs~\cite{DBLP:journals/tmlr/OquabDMVSKFHMEA24}; (2) intra-region distillation to transfer the semantic region representations to patch tokens; and (3) region-wise relational distillation to enhance discriminative feature alignment.

\subsection{Insight of Self-Distillation}\label{sec:background}
We begin by reviewing self-distillation approaches~\cite{DBLP:conf/iclr/WuZX0L0L24, DBLP:conf/cvpr/WangCLKCT25} for fine-tuning CLIP image encoders. Given an image $\mathbf{X}\in \mathbb{R}^{H \times W}$, it is randomly partitioned into $m\times n$ crops. A pretrained CLIP image encoder~\cite{DBLP:journals/corr/abs-2303-15389} is kept frozen as the teacher, while another instance of the same encoder is used as the student.

For each crop $\mathbf{X}^{i,j}$, where $i \in \{0, \ldots, m-1\}$ and $j \in \{0, \ldots, n-1\}$, the student encoder produces a dense feature map $\mathcal{S}^{i,j}_{dense}$, and the teacher encoder outputs [CLS] token representation $\mathcal{T}^{i,j}_{cls}$. The distillation objective aligns the teacher’s representation $\mathcal{T}^{i,j}_{cls}$ with a region-level representation, which is pooled from the student’s dense feature map and can be represented as $\text{Pool}(\mathcal{S}^{i,j}_{dense})$. This alignment encourages the student’s local features to inherit the teacher’s region semantics, thereby enhancing the vision–language correspondence of CLIP’s dense representations. This distillation process can be formulated as:
\begin{equation} \label{eq: self distillation}
    \mathcal{L}=\frac{1}{m\times n}\sum_{i}^{m-1}\sum_{j}^{n-1}(1-\frac{\text{Pool}(\mathcal{S}^{i,j}_{dense})\cdot \mathcal{T}^{i,j}_{cls}}{\left | \text{Pool}(\mathcal{S}^{i,j}_{dense}) \right |\cdot \left | \mathcal{T}^{i,j}_{cls} \right |}).
\end{equation}

\begin{figure}[!htbp]
    \centering
    \includegraphics[width=0.9\linewidth]{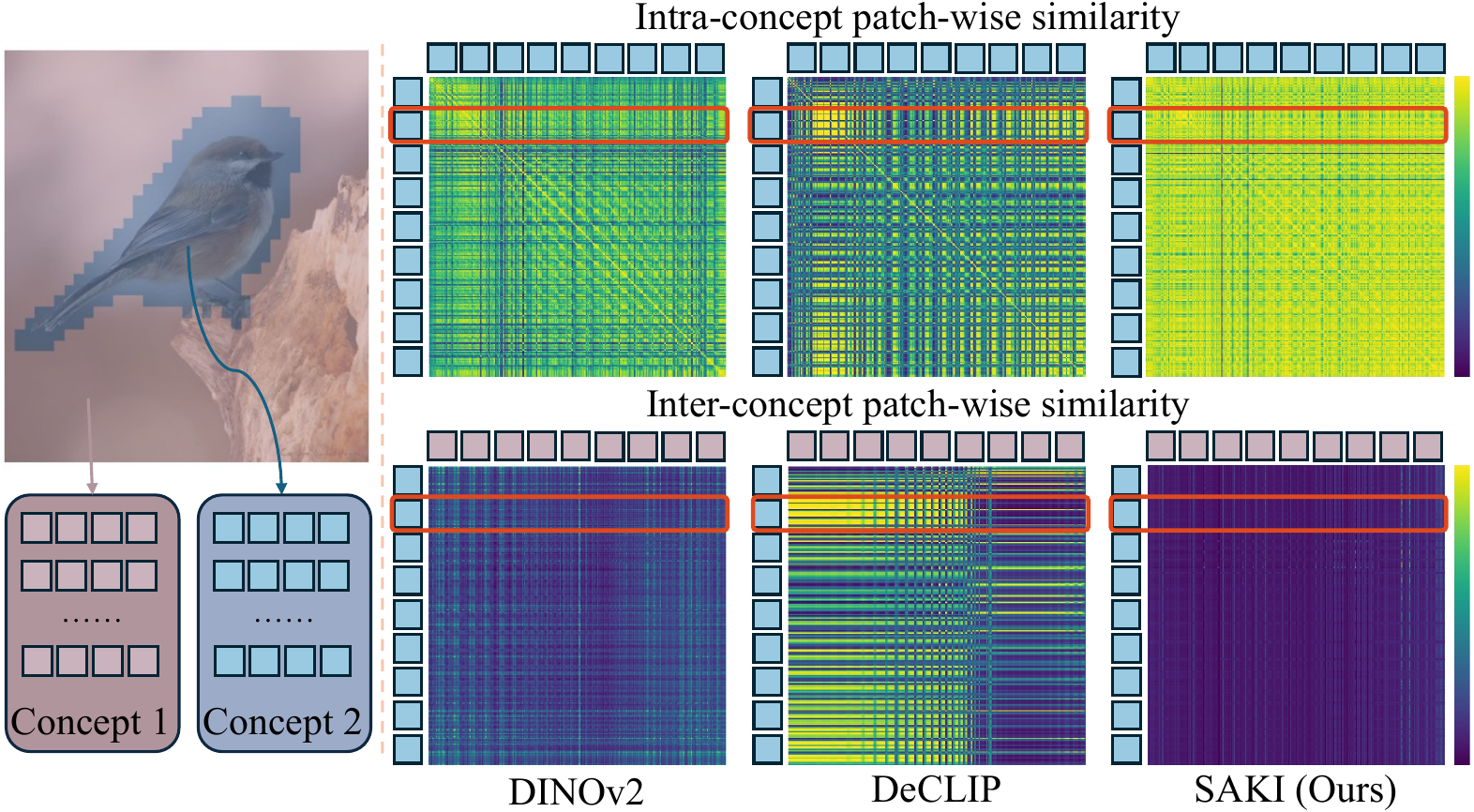}
    \caption{\textbf{Intra-concept and inter-concept similarity visualization.} DINOv2~\cite{DBLP:journals/tmlr/OquabDMVSKFHMEA24} and~\methodname~show coherent intra-concept similarity and clearer inter-concept separation, while DeCLIP~\cite{DBLP:conf/cvpr/WangCLKCT25} exhibits less structured similarity patterns.}
    \label{fig:insight self-distill}
\end{figure}

In Sec.~\ref{sec:intro}, we have discussed the adverse effects arising from the absence of object-level semantics during the distillation process. To further elucidate the underlying mechanism, we present an illustrative example in Fig.~\ref{fig:insight self-distill}. In particular, the input image is partitioned into two semantic concepts: the background (Concept 1, shown in brown) and the foreground object “bird” (Concept 2, shown in blue). Intuitively, patch-wise similarities among dense features between patches from different concepts should be uniformly low, indicating a clear boundary for dense prediction. This expected pattern is not coincidental but rather naturally aligns with the similarity structure of VFM features~\cite{DBLP:journals/tmlr/OquabDMVSKFHMEA24}. However, the recent SOTA method DeCLIP~\cite{DBLP:conf/cvpr/WangCLKCT25} exhibits an inverse similarity distribution, where the semantic coherence among various concepts appears fragmented. As shown in Fig.~\ref{fig:insight self-distill}, certain patch tokens belonging to different concepts display undesirably high similarities. It exhibits a distinct grid-like pattern that demonstrates a fragmented feature representation. We attribute this issue to its random crop distillation mechanism, where cropping without object-centric guidance often yields patches containing incomplete or semantically irrelevant fragments. These random crops force the model to minimize distances between spatially adjacent but semantically disparate regions, making it undergo a semantic drift across object boundaries. Consequently, the distilled features fail to capture object-centric representations, leading to suboptimal cross-concept discrimination.

\begin{figure}[!tb]
    \centering
    \includegraphics[width=0.94\linewidth]{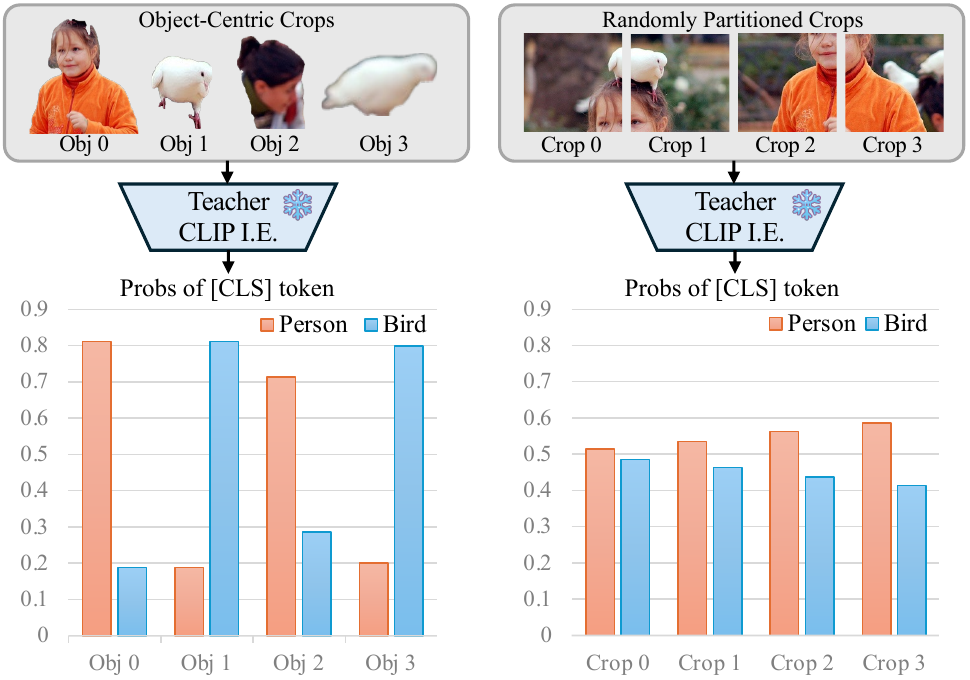}
    \caption{\textbf{Prediction probability of [CLS] tokens.} Random crops produce mixed semantics, whereas object-centric crops yield more category-aligned and separable predictions.}
    \label{fig:clstoken}
\end{figure}

This issue also appears in the region-level teacher signal. The objective in Eq.~\ref{eq: self distillation} aligns the teacher [CLS] token with a student region representation obtained by RoI pooling~\cite{he2017mask}. Since random crops often mix partial objects or background, their [CLS] tokens capture blended semantics and show lower prediction confidence, as shown in Fig.~\ref{fig:clstoken}. Distilling these mixed signals into dense features causes object-level semantic confusion and the irregular similarity structure in Fig.~\ref{fig:insight self-distill}.

\subsection{SAKI}\label{sec:method}
To mitigate these problems, we incorporate \textit{object-level} semantic structure into region representation learning. As shown in Fig.~\ref{fig:clstoken}, [CLS] tokens from object-consistent regions capture more category-aligned semantics than random crops. Based on this insight,~\methodname~fine-tunes the CLIP image encoder through semantic-aware mask distillation.

\subsubsection{Semantic Aware Mask Generation} \label{sec: mask generation}
Given an input image $\mathbf{X}$, we employ a VFM to extract its dense feature map $\mathcal{X}_{VFM}\in \mathbb{R}^{n \times d}$, where $n$ is the number of patches and $d$ is the channel number. Prior studies~\cite{DBLP:journals/tmlr/OquabDMVSKFHMEA24, DBLP:conf/iccv/CaronTMJMBJ21} have demonstrated that $\mathcal{X}_{VFM}$ encodes rich and transferable semantic representations. To exploit this property, we apply K-Means clustering to the patch tokens of $\mathcal{X}_{VFM}$, which partitions them into $R$ disjoint clusters $\mathcal{C} = \{\mathbf{C}^1, \ldots, \mathbf{C}^R\}$. Each cluster $\mathbf{C}^r$ groups patch tokens that share a similar semantic pattern to form \textit{object-centric} regions.

Corresponding to these clusters, we generate $R$ non-overlapping binary masks $\mathcal{M} = \{\mathbf{M}^1, \ldots, \mathbf{M}^R\}$, where each mask $\mathbf{M}^r$ marks the spatial extent of the patches belonging to cluster $\mathbf{C}^r$. In this way, the generated semantic-aware masks preserve coherent \textit{object-centric} structures within the input image, facilitating our semantically informative region-level processing subsequently.

\subsubsection{Intra-Region Distillation} \label{sec:distill}
Guided by the semantic-aware masks $\mathcal{M}$, we first obtain region-specific dense features from the student feature map $\mathcal{S}_{dense}\in \mathbb{R}^{n \times d}$. For each semantic region (also denoted as cluster) $r$, the corresponding region-level dense feature is computed as:
\begin{equation} \label{eq: get region dense}
\mathcal{S}^{r}_{dense} = \mathcal{S}_{dense} \odot \mathcal{M}^{r},
\end{equation}
where $\odot$ denotes element-wise multiplication. Ideally, $\mathcal{S}^{r}_{dense}$ should capture the fine-grained representation of object $r$. However, prior studies~\cite{DBLP:conf/iclr/WuZX0L0L24, DBLP:conf/eccv/LanCKWFZ24a, wysoczanska2023clipdino} have shown that CLIP’s dense features are often contaminated by irrelevant semantic signals from out-of-region patches and global context, leading to suboptimal object discrimination. To this end, we perform an intra-region distillation mechanism, which refines $\mathcal{S}^{r}_{dense}$ within the semantic region $r$, so as to enforce the semantic coherence with local object signals.

Specifically, we apply region-level pooling~\cite{he2017mask} to obtain the pooled representation of $\mathcal{S}^{r}_{dense}$, denoted as $\mathcal{s}^{r}_{dense}\in \mathbb{R}^{1\times d}$. Concurrently, the semantic-aware masks $\mathcal{M}$ are used to crop the input image, yielding region-specific image patches $\mathbf{X}^{r}$ belonging to semantic region $r$. These cropped regions are then fed into the teacher CLIP image encoder to extract the [CLS] token $\mathcal{T}^{r}_{cls} \in \mathbb{R}^{1\times d}$, which encodes the region-level category context inherently aligned with the textual concept of region $r$~\cite{DBLP:conf/icml/RadfordKHRGASAM21, DBLP:journals/corr/abs-2303-15389}.
To transfer this semantic context to the student feature representation, we minimize the cosine distance between the region-level dense feature $\mathcal{s}^{r}_{dense}$ and the corresponding teacher [CLS] token $\mathcal{T}^{r}_{cls}$, thereby guiding the student features to acquire object-centric, language-aligned semantics. This distillation can be formulated as:
\begin{equation} \label{eq: region self distill}
    \mathcal{L}_{self} = \sum_{r=1}^R(1-\frac{\mathcal{s}^{r}_{dense}\cdot\mathcal{T}^{r}_{cls}}{\|\mathcal{s}^{r}_{dense}\|\cdot \|\mathcal{T}^{r}_{cls}\|}).
\end{equation}

While Eq.~\ref{eq: region self distill} successfully transfers region category context from the region-level [CLS] token to corresponding dense feature representations, another challenge arises regarding the semantic coherence among intra-region patch features. 
Eq.~\ref{eq: region self distill} is applied to the region-level representation, derived by pooling the dense feature map.
However, directly transferring this supervision equally to all patch tokens within the region can be suboptimal, as it neglects the semantic variations among patches~\cite{yeo2025atas}, leading to an inconsistent feature structure within the corresponding region. To mitigate it, we further encourage patch-wise semantic consistency within each region by leveraging the internal correlations from VFM. In particular, we utilize the patch-wise correlation structure of the masked VFM dense feature $\mathcal{X}_{VFM}^{r}$ as a guidance to align with the correlation structure of the student’s dense feature $\mathcal{S}^{r}_{dense}$. This objective is formulated as follows,

\begingroup \small
\begin{equation} \label{eq: region vfm distill}
    \mathcal{L}_{corr} = \frac{1}{R}\sum_{r=1}^R\|\frac{\mathcal{X}_{VFM}^{r}(\mathcal{X}_{VFM}^{r})^{\top}}{\|\mathcal{X}^{r}_{VFM}\|^2}-\frac{\mathcal{S}^{r}_{dense}(\mathcal{S}^{r}_{dense})^{\top}}{\|\mathcal{S}^{r}_{dense}\|^2}\|_F,
\end{equation}
\endgroup
where $\| \cdot \|_{F}$ denotes the Frobenius norm, $\| \cdot \|^{2}$~indicate per-token $\ell_2$~normalization. 
We define the overall intra-region distillation objective as the combination of $\mathcal{L}_{self}$ and $\mathcal{L}_{corr}$, which optimizes the region-level semantic representation. It is formulated as:
\begin{equation}\label{eq: region distill}
\mathcal{L}_{intra} = \mathcal{L}_{self} + \mathcal{L}_{corr}.
\end{equation}

\subsubsection{Region-Wise Relational Distillation} \label{sec: contrastive}
While intra-region distillation encourages dense features to capture object-level semantics, it operates solely within each region. This isolation limits the model's ability to discern semantic relationships across regions, resulting in a convergence to a local optimum. To address this limitation, we introduce region-wise relational distillation that explicitly models relationships between various regions to enhance feature discrimination.

Upon obtaining the semantic-aware clusters $\mathcal{C}$ from VFM, we establish relational subsets based on patch-level cluster assignments. Specifically, patches within the same cluster $\mathbf{C}^{r}$ constitute the semantic-aligned subset of VFM features, defined as $P^{r}_{VFM}=\{\, \mathcal{X}_{VFM}^{i}|\mathcal{X}_{VFM}^{i}\in \mathbf{C}^{r} \,\}$, where $i$ indexes the patch tokens. The corresponding subset for student's dense features is gathered from the same spatial locations in its feature map, denoted as $P^{r}_{dense}= \{\, \mathcal{S}^{i}_{dense}|\mathcal{S}^{i}_{dense}\in\mathbf{C}^{r} \,\}$. 
Meanwhile, patch tokens belonging to clusters other than cluster $r$ are collected to form the semantic-separated subset of VFM features, defined as
$N^{r}_{VFM} = \{\, \mathcal{X}_{VFM}^{i} \mid \mathcal{X}_{VFM}^{i} \in \mathbf{C}^{k}, k \neq r \,\}$.
As discussed in Sec.~\ref {sec:intro}, CLIP image encoder often produces spatially fragmented dense representations. In contrast, VFM features exhibit stronger region-level coherence and discriminative capacity. Therefore, we utilize the semantic relations from VFM as structural guidance to refine CLIP's dense features. The region-wise alignment term $\Delta_{align}$ and separation term $\Delta_{sep}$ are respectively formulated as:

\begingroup
\footnotesize
\begin{equation}
\begin{aligned}
    \Delta_{align}^{r} &= (P^{r}_{VFM}(P^{r}_{VFM})^{\top}-b_{align}) \odot(1-P^{r}_{dense}(P^{r}_{dense})^{\top}),\\
    \Delta_{sep}^{r} &= (N^{r}_{VFM}(P^{r}_{VFM})^{\top}-b_{sep}) \odot(1-N^{r}_{dense}(P^{r}_{dense})^{\top}),
\end{aligned}
\end{equation}
\endgroup

\noindent where $b_{align}$ and $b_{sep}$ are bias terms that impose a uniform negative pressure to modulate the relational strength. 
Our goal is to encourage the student's dense features to align with the relational structure of VFM features by minimizing these terms. 
Particularly, we formulate the penalty terms as the complement of the pairwise similarity matrix derived from the student’s dense features, then perform element-wise product with VFM similarities.

That is to say, when the similarity between VFM features is high (positive correlation), the corresponding similarity between student features is also enforced to be high, and vice versa. Our region-wise relational distillation is calculated as:
\begin{equation}
    \mathcal{L}_{relation} = \sum_{r=1}^{R}w^{r}(\bar{\Delta}_{align}^{r} +\bar{\Delta}_{sep}^{r}),
\end{equation}
where $\bar{\Delta}$ denotes the element-wise mean of the matrix, $w^{r}$ serves as a normalization weight reflecting the relative size of region $r$, which is defined as the ratio between the number of tokens within region $r$ and the total number of tokens in the image. 
As shown in Fig.~\ref{fig:insight self-distill}, our \methodname~exhibits better semantic coherence, where patch tokens of the same concept show high correlations, and those of different concepts show lower correlations. Its exhibition indicates that our region-wise relational distillation restores coherent intra-concept similarity and distinct inter-concept separation.

Overall, our intra-region distillation and region-wise relational distillation work in concert to achieve our semantic-aware mask distillation, formulated as:
\begin{equation}
    \mathcal{L} = \mathcal{L}_{intra} + \lambda\mathcal{L}_{relation},
\end{equation}
where $\mathcal{\lambda}$ denotes the scaling coefficient.

\begin{table*}[!t]
  \centering
  \small
  \setlength\tabcolsep{6pt}
  \makebox[\textwidth][c]{\scalebox{0.82}{\begin{tabular}{lccc}
    \multicolumn{4}{c}{\textbf{(a) OV-COCO benchmark}} \\[0.4em]
    \toprule
    Method & Supervision & Backbone & $\text{AP}_{50}^{\text{Novel}}$ \\
    \midrule
    \rowcolor[HTML]{EFEFEF}\multicolumn{4}{l}{\color{gray} Annotation-based Transfer Learning Methods} \\
    OV-DQUO \cite{ovdquo} & CLIP     & RN50       & 39.2 \\
    RegionCLIP \cite{regionclip} & Caption  & RN50x4       & 39.3 \\
    CORA \cite{DBLP:conf/cvpr/WuZZL23} & CLIP   & RN50x4    & 41.7 \\
    RO-ViT \cite{kim2023region} &  CLIP   & ViT-L/16     & 33.0 \\
    CFM-ViT \cite{CFM} & CLIP   & ViT-L/16     & 34.1 \\
    F-ViT \cite{DBLP:conf/iclr/WuZX0L0L24} & CLIP  & ViT-B/16  & 17.5 \\
    \midrule
    \rowcolor[HTML]{EFEFEF}\multicolumn{4}{l}{\color{gray} Knowledge-Distillation Transfer Learning Methods} \\
    F-ViT + CLIPself~\cite{DBLP:conf/iclr/WuZX0L0L24} & CLIP     & ViT-B/16       & 37.6 \\
    F-ViT + DeCLIP~\cite{DBLP:conf/cvpr/WangCLKCT25} & CLIP     & ViT-B/16       & 41.1 \\
    F-ViT + DenseVLM~\cite{li2024unbiased} & CLIP     & ViT-B/16       & 33.1 \\
    F-ViT + ATAS~\cite{yeo2025atas} & CLIP     & ViT-B/16       & 37.2 \\
    F-ViT + SAKI (Ours) & CLIP     & ViT-B/16       & \textbf{42.0} \\
    \bottomrule
  \end{tabular}}\hspace{1em}\scalebox{0.82}{\begin{tabular}{lccc}
    \multicolumn{4}{c}{\textbf{(b) OV-LVIS benchmark}} \\[0.4em]
    \toprule
    Method & Supervision & Backbone & $\text{mAP}_{r}$ \\
    \midrule
    \rowcolor[HTML]{EFEFEF}\multicolumn{4}{l}{\color{gray} Annotation-based Transfer Learning Methods} \\
    CORA$^{+}$ \cite{DBLP:conf/cvpr/WuZZL23} &Caption & RN50x4 & 28.1 \\
    F-VLM \cite{fvlm} &CLIP & RN50x64 & 32.8 \\
    OV-DQUO \cite{ovdquo} &CLIP & ViT-B/16 & 29.7 \\
    Detic \cite{detic} & Caption   & Swin-B & 33.8 \\
    RO-ViT \cite{kim2023region} &CLIP & ViT-H/16 & 34.1 \\
    F-ViT \cite{DBLP:conf/iclr/WuZX0L0L24} &CLIP & ViT-B/16 & 11.5 \\
    \midrule
    \rowcolor[HTML]{EFEFEF}\multicolumn{4}{l}{\color{gray} Knowledge-Distillation Transfer Learning Methods} \\
    F-ViT + CLIPself~\cite{DBLP:conf/iclr/WuZX0L0L24} & CLIP     & ViT-B/16       & 25.3 \\
    F-ViT + DeCLIP~\cite{DBLP:conf/cvpr/WangCLKCT25} & CLIP     & ViT-B/16       & 26.8 \\
    F-ViT + DenseVLM~\cite{li2024unbiased} & CLIP     & ViT-B/16       & 23.9 \\
    F-ViT + ATAS~\cite{yeo2025atas} & CLIP     & ViT-B/16       & 25.8 \\
    F-ViT + SAKI (Ours) & CLIP     & ViT-B/16       & \textbf{27.8} \\
    \bottomrule
  \end{tabular}}}
  \caption{Results on open-vocabulary object detection. `Caption' indicates that the method learns the open-vocabulary knowledge from extra image-text pairs and `CLIP' refers to transferring knowledge from CLIP. Best results are marked with \textbf{bold}.}
  \label{tab-ovod}
\end{table*}
\begin{table*}[!htbp]
    \setlength\tabcolsep{1.5pt}
    \centering
    \small
    \begin{tabular}{l|ll|ccccccc}
    \toprule[0.3mm]
    Method & Backbone & Dataset & ADE847 & Context459 & ADE150 & Context59 & VOC20 & VOC21\\
    \midrule
    \rowcolor[HTML]{EFEFEF}\multicolumn{9}{l}{\color{gray} Annotation-based Transfer Learning Methods} \\
    FC-CLIP \cite{yu2023convolutions}  & ConvNeXt-L & Panoptic & 14.8   &18.2  &34.1   & 58.4   & 95.4   & 81.8   \\
    CAT-Seg \cite{cho2024cat} &ViT-B/16  &Stuff  &12.0  &19.0  &31.8  &57.5   &94.6   &77.3   \\
    \midrule
    \rowcolor[HTML]{EFEFEF}\multicolumn{9}{l}{\color{gray} Knowledge-Distillation Transfer Learning Methods} \\
     CAT-Seg+CLIPself$^*$~\cite{DBLP:conf/iclr/WuZX0L0L24} & ViT-B/16  & Stuff  & 12.7 & 18.6 & 31.7 & 56.7 & 94.5 & 75.8 \\
     CAT-Seg+DenseVLM~\cite{li2024unbiased} & ViT-B/16  & Stuff  & 12.2 & 18.7 & 34.1 & - & - & - \\
     CAT-Seg+ATAS$^*$~\cite{yeo2025atas} & ViT-B/16  & Stuff  & 12.7 & 19.6 & 32.4 & 58.0 & 95.1 & 76.8 \\
     CAT-Seg+DeCLIP$^\dagger$~\cite{DBLP:conf/cvpr/WangCLKCT25} & ViT-B/16  & Stuff  & \underline{14.9}  & \underline{21.1} & \underline{36.1} & \underline{60.6} & \underline{96.5} & \underline{81.3} \\
     CAT-Seg+SAKI (Ours) & ViT-B/16  & Stuff  & \textbf{15.8} & \textbf{21.7} & \textbf{36.8} & \textbf{61.2} & \textbf{96.6} & \textbf{81.9} \\
    \bottomrule[0.3mm]
    \end{tabular}
    \caption{Results on open-vocabulary semantic segmentation. Knowledge-distillation methods are evaluated using official codes, while others are directly sourced from reported results. $^*$ denotes that we follow ATAS~\cite{yeo2025atas} to re-implement the result using new CAT-Seg~\cite{cho2024cat} version. $^\dagger$ denotes the reproduced results using official weights. Best and second-best results are marked \textbf{bold} and \underline{underline} respectively. This SAKI version is equipped with DINOv2-Reg.}
\label{tab-ovss}
\end{table*}
\section{Experiment}
\subsection{Experimental Settings}
\textbf{Evaluation and Datasets}
We conducted comprehensive experiments among multiple open-vocabulary dense perception tasks, including object detection, termed OVOD, and semantic segmentation, termed OVSS.
Following previous works~\cite{li2024unbiased,DBLP:conf/cvpr/WangCLKCT25,DBLP:conf/iclr/WuZX0L0L24}, we evaluate our model on OV-COCO~\cite{coco} and OV-LVIS~\cite{lvis}
benchmarks for OVOD, as well as Cityscapes~\cite{cityscapes}, ADE20K~\cite{ade20k}, VOC~\cite{pascal-voc}, Context~\cite{pascalcontext}, COCO-stuff~\cite{coco} and COCO-object~\cite{coco} benchmarks for OVSS. We follow previous works~\cite{DBLP:conf/iclr/WuZX0L0L24,DBLP:conf/cvpr/WangCLKCT25} that utilize EVA-CLIP~\cite{DBLP:journals/corr/abs-2303-15389} of ViT-B/16 size as our CLIP model for a fair comparison. More experiments are provided in the supplementary materials.

\noindent
\textbf{Implementation Details}. Our SAKI is trained on training set images of the COCO2017~\cite{coco} dataset using 4 NVIDIA 3090 GPUs for 6 epochs. The overall batch size is set to 16, and the AdamW optimizer~\cite{loshchilov2017decoupled}, with a learning rate of 1e-5 and a weight decay of 0.1, is employed during the training process. The bias terms $b_{align}$ and $b_{sep}$ are set to -0.02 and 0.6. The loss coefficient $\lambda$ is set to 1.0. We use DINOv2-Reg~\cite{darcet2023register} and DINOv3~\cite{simeoni2025dinov3} as the VFM, and more choices of VFMs are discussed in the supplementary.

\subsection{Comparison with State-of-the-art Methods}
Our SAKI is a distilled version of CLIP with enhanced feature representation. Hence, the CLIP backbone of existing OVOD and OVSS methods can be replaced by our SAKI to evaluate the effectiveness. Qualitative comparisons will be provided in the supplementary materials due to space limitations.

\noindent
\textbf{Open-vocabulary Object Detection}.
Following previous methods~\cite{DBLP:conf/iclr/WuZX0L0L24,DBLP:conf/cvpr/WangCLKCT25}, we take F-ViT~\cite{DBLP:conf/iclr/WuZX0L0L24} as the baseline to compare our SAKI with various OVOD methods. Tab.~\ref{tab-ovod} illustrates the evaluation performance on OV-COCO~\cite{coco} and OV-LVIS~\cite{lvis} benchmarks. Specifically, SAKI improves the original CLIP distillation method CLIPself~\cite{DBLP:conf/iclr/WuZX0L0L24} by 4.4 point of AP$^{\text{Novel}}_{50}$ on OV-COCO benchmark, as well as 2.5 point of mAP$_r$ on OV-LVIS benchmark. Our SAKI also outperforms the recent knowledge-distillation SOTA method DeCLIP~\cite{DBLP:conf/cvpr/WangCLKCT25}, which indicates its effectiveness.

\noindent
\textbf{Open-vocabulary Semantic Segmentation}.
For OVSS, we replace the backbone of the SOTA method CAT-Seg~\cite{cho2024cat}
with our SAKI, which aligns with previous methods~\cite{DBLP:conf/iclr/WuZX0L0L24,DBLP:conf/cvpr/WangCLKCT25}. Tab.~\ref{tab-ovss} shows that our SAKI significantly enhances performance on all datasets. In particular, SAKI achieves improvements of 3.8\% and 2.7\% mIoU over CAT-Seg~\cite{cho2024cat} on ADE847 and Context459, respectively, both of which are challenging benchmarks characterized by a considerably larger set of semantic categories for OVSS. Our SAKI also surpasses the recent knowledge-distillation method DeCLIP~\cite{DBLP:conf/cvpr/WangCLKCT25}, demonstrating its effectiveness.

\noindent
\textbf{Open-vocabulary Semantic Segmentation based on vision-language features}.
This setting directly computes the cosine similarity between visual and textual embeddings from frozen CLIP backbones without extra tunable modules, which assigns each pixel to a category as the segmentation result. Therefore, it serves as an effective way to evaluate the dense feature representation. We follow the previous methods~\cite{SFP,DBLP:conf/eccv/LanCKWFZ24a} for a fair comparison, where the VOC~\cite{pascal-voc} and Context~\cite{pascalcontext} are categorized into: 1) with a background class, namely VOC21 and Context60; 2) without the background class, namely VOC20 and Context59. 
As shown in Tab.~\ref{tab-tfovss}, our SAKI consistently achieves promising performance with both DINOv2 and DINOv3. Specifically, SAKI with DINOv2 obtains the best performance with an average mIoU of 43.3\%, which surpasses the knowledge distillation method DeCLIP~\cite{DBLP:conf/cvpr/WangCLKCT25} with 3.9\% and 1.9\% mIoU gains on VOC21 and VOC20, respectively. Meanwhile, SAKI with DINOv3 achieves a comparable average performance of 42.9\% while further improving 1.3\% and 1.1\% mIoU on Cityscapes and ADE20K. These consistent gains demonstrate that SAKI can generate more discriminative features for open-vocabulary dense perception.

\begin{table*}[!htbp]
    \setlength\tabcolsep{2.0pt}
    \centering
    \small
    \begin{tabular}{lccc|ccccc|c}
        \toprule[0.3mm]
        \multirow{2.5}{*}{Method} & \multicolumn{3}{c}{With a background category} & \multicolumn{5}{c}{Without background category} & \multirow{2.5}{*}{Avg} \\
        \cmidrule(lr){2-4} \cmidrule(lr){5-9}
        & VOC21  & Context60 & COCO-Obj & VOC20 & CityScape & Context59 & ADE & COCO-Stf &  \\
        \midrule
        CLIP \cite{DBLP:conf/icml/RadfordKHRGASAM21} & 18.8 & 9.9  & 8.1  & 49.4 & 6.5  & 11.1 & 3.1  & 5.7  & 14.1 \\
        \midrule
        OVSeg \cite{ovsegmentor}& 53.8 & 20.4 & 25.1 & -    & -    & -    & 5.6  & -    & -  \\
        CLIP-DINOiser \cite{wysoczanska2023clipdino}& \underline{62.1}  &32.4  &34.8 &80.9  &31.7  &35.9  &20.0  &24.6  &40.3 \\
        SCLIP \cite{wang2023sclip}& 59.1 & 30.4 & 30.5 & 80.4 & 32.2 & 34.2 & 16.1 & 22.4 & 38.2 \\
        ClearCLIP \cite{lan2024clearclip} &51.8  &32.6  &33.0 & 80.9  &30.0  &35.9  &16.7  &23.9  &38.1  \\
        \midrule
        CLIPself$^\dagger$~\cite{DBLP:conf/iclr/WuZX0L0L24} & 44.5 & 24.2 & 25.8 & 72.4 & 17.3 & 27.6 & 14.7 & 19.3 & 30.7  \\
        DenseVLM$^\dagger$~\cite{li2024unbiased} & 46.3  & 27.0 & 27.0 & 78.8 & 24.0  & 30.1 & 17.3  & 20.1 & 33.8 \\
        ATAS$^*$~\cite{yeo2025atas} & -  & - & - & 80.6 & 27.5 & 33.0 & 15.0 & 21.4 & - \\
        DeCLIP$^*$ \cite{DBLP:conf/cvpr/WangCLKCT25} & 59.7  &35.3 &36.4  & 85.0 &32.8  &39.2 &21.9 &25.3 & 41.9 \\ \midrule
        SAKI (Ours) (DINOv2-Reg-Base) & \textbf{63.6}  & \textbf{36.3} & \textbf{37.5} & \textbf{86.9} & \underline{33.3} & \textbf{39.9} & \underline{22.3} & \textbf{26.2} & \textbf{43.3} \\
        SAKI (Ours) (DINOv3-Base) &  61.5 & \underline{35.9} & \underline{37.1} & \underline{85.6} &  \textbf{34.6} & \underline{39.3} & \textbf{23.4} & \underline{25.7} & \underline{42.9} \\
        \bottomrule[0.3mm]
    \end{tabular}
    \caption{Results on open-vocabulary semantic segmentation based on vision-language features that directly use the cosine similarity for segmentation. $^\dagger$ denotes that the results are calculated using official codes and weights. $^*$ denotes that the results are sourced from the best setting in the paper. Best and second-best results are marked via \textbf{bold} and \underline{underline} respectively.}
\label{tab-tfovss}
\end{table*}
\subsection{Ablation Study} \label{sec:ablation}
\begin{figure}[htbp]
    \centering
    \includegraphics[width=0.95\linewidth]{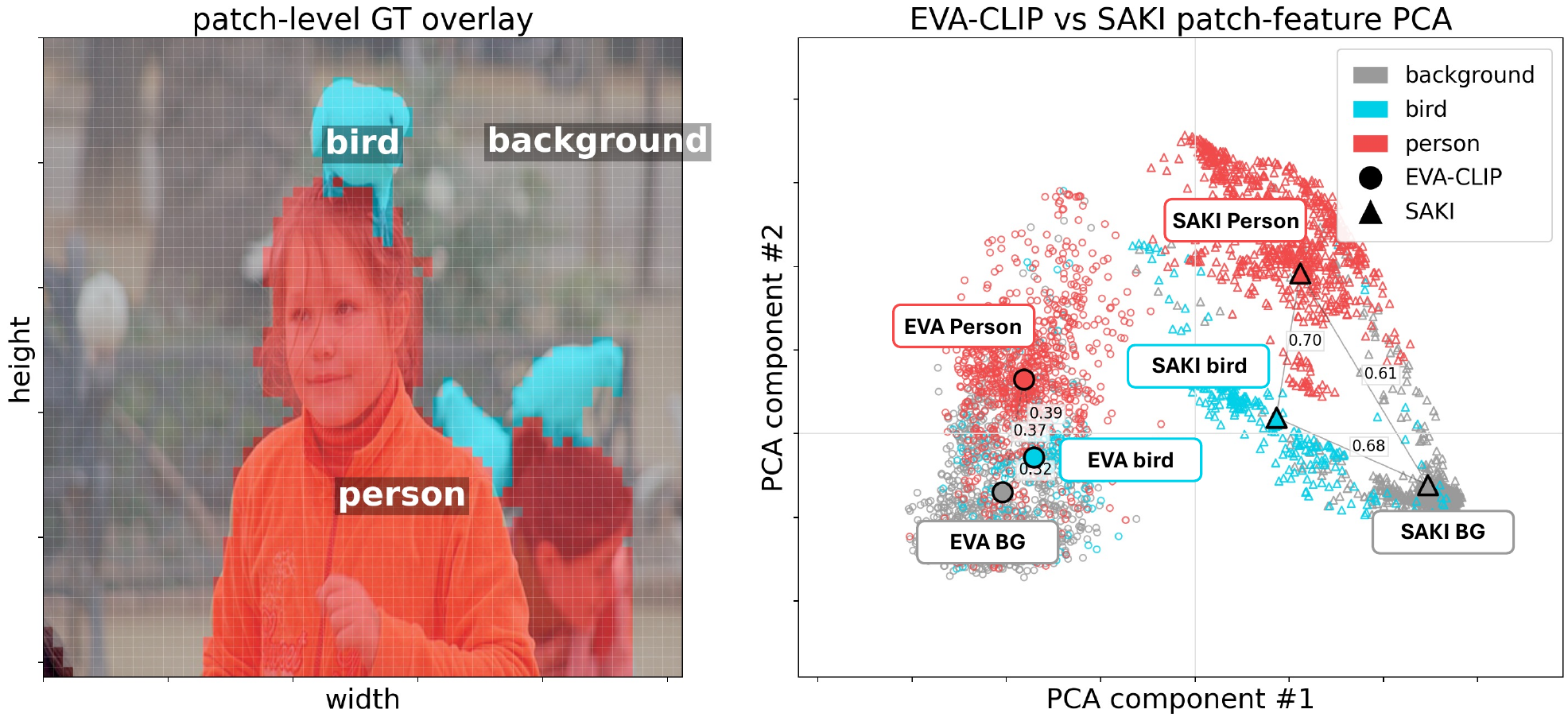}
    \caption{\textbf{PCA visualization of object-centric dense features.} Compared with EVA-CLIP,~\methodname~produces more compact feature distributions within the same object region and clearer separation across different object regions, indicating stronger object-centric semantic organization.}
    \label{fig:object-centric}
\end{figure}

\noindent
\textbf{Does SAKI induce object-centric learning?}
We first analyze whether \methodname~makes CLIP dense features more object-centric. Fig.~\ref{fig:object-centric} provides a PCA visualization of patch features, where~\methodname~forms more compact feature inside the same object region and more separable distributions across different ones than EVA-CLIP~\cite{DBLP:journals/corr/abs-2303-15389}. This qualitative pattern is consistent with our objective: intra-region distillation encourages patches from the same semantic region to share coherent object semantics, while region-wise relational distillation enlarges the distinction between different regions.

We further quantify this object-centric feature geometry in Tab.~\ref{table: object distance}. Compared with EVA-CLIP,~\methodname~reduces the intra-object distance from 0.62 to 0.33 and increases the inter-object distance from 0.32 to 0.68 on COCO-Stuff. These quantitative results show that the learned dense features are more compact within object regions and more discriminative across regions. Together, Fig.~\ref{fig:object-centric} and Tab.~\ref{table: object distance} support that VFM-clustered semantic regions provide effective object-level units for learning stronger dense representations.
We further conduct a handcrafted cluster analysis to test whether the benefit comes from object-level grouping rather than arbitrary partitioning. As shown in Tab.~\ref{table: fail clusters}, we perturb the VFM clusters by merging adjacent regions, separating a region into smaller parts, introducing mild background leakage, and replacing semantic clusters with random clusters.
\begin{table}[htb]
    \centering
    \small
    \setlength\tabcolsep{3.3pt}
    \scalebox{0.90}{
    \begin{tabular}{lcc}
    \toprule
        Method & Intra-object dist. $\downarrow$ & Inter-object dist. $\uparrow$ \\ \midrule
        EVA-CLIP & 0.62 & 0.32 \\
        \methodname & \textbf{0.33} & \textbf{0.68} \\ \bottomrule
    \end{tabular}}
    \caption{\textbf{Quantitative analysis of object-level feature geometry on COCO-Stuff.} Lower intra-object distance and higher inter-object distance indicate more compact object regions and stronger separation between different regions.}
    \label{table: object distance}
\end{table}
The perturbation results show that \methodname~can tolerate imperfect cluster boundaries as the cluster assignment preserves object-centric semantic grouping. When clusters are merged, separated, or mildly contaminated by background regions, the performance decreases moderately because the generated masks still roughly cover coherent object or stuff regions. In contrast, random clustering yields a substantial drop, indicating that the gain does not come from simply partitioning an image into regions. \methodname~benefits from VFM clusters that provide meaningful units to retain object-level semantic membership for intra-region consistency and inter-region separation.

\begin{table}[!ht]
\centering
\footnotesize
\scalebox{0.95}{
\begin{tabular}{lccccc}
\toprule
    Setting & Normal & Merge & Separate & BG-leak & Random \\ \midrule
    VOC20& 86.9& 84.3 & 84.6 & 86.4 & 54.5\\ 
    ADE& 22.3 & 20.6 & 20.2 & 21.9 &12.7\\ 
    COCO-stf& 26.2& 24.6 & 24.2 & 25.7 & 11.7\\ \bottomrule
\end{tabular}}
\caption{Handcrafted cluster perturbation analysis. Merge, Separate, and BG-leak preserve partial object coverage, while Random destroys the object-level grouping.}
\label{table: fail clusters}
\end{table}

\noindent
\textbf{Effect of each component}.~Tab.~\ref{table: ablation component} presents the impact of each component on \methodname's performance. Incorporating all components yields the best results, which underscores the contribution of each to the overall effectiveness. Notably, removing $\mathcal{L}_{relation}$ results in a notable performance drop ($-1.2\%$ and $-0.9\%$ mIoU on VOC20 and COCO-Stuff), highlighting the importance of region-wise relation in enhancing feature separability. Moreover, incorporating $\mathcal{L}_{corr}$ further improves performance by promoting semantic coherence within each region ($+0.6\%$ mIoU on VOC20).

\begin{table}[!tb]
    \centering
    \small
    \setlength\tabcolsep{2pt}
    \begin{tabular}{ccc|ccc}
    \toprule
        $\mathcal{L}_{self}$ & $\mathcal{L}_{corr}$ & $\mathcal{L}_{relation}$ & VOC20 & ADE & COCO \\ \midrule
        $\checkmark$ & ~ & ~ & 85.5 & 21.7 & 25.4 \\ 
        $\checkmark$ & $\checkmark$ & ~ & 85.7 & 21.9 & 25.3 \\ 
        $\checkmark$ & ~ & $\checkmark$ & 86.3 & 21.8 & 25.7 \\ 
        $\checkmark$ & $\checkmark$ & $\checkmark$ & 86.9 & 22.3 & 26.2 \\ \bottomrule
    \end{tabular}
    \caption{\textbf{Component analysis.} We validate the core components of~\methodname~by ablating each component.}
    \label{table: ablation component}
\end{table}

\section{Conclusion}
In this work, we investigate the role of \textit{object-centric} semantics and reveal the limitation of existing open-vocabulary perception methods that overlook this crucial aspect. To address it, we propose SAKI, a novel framework that distills the CLIP image encoder by explicitly incorporating object-centric semantic structures. SAKI derives semantic regions by clustering VFM features and enhances object-level understanding through intra-region distillation, including regional [CLS] representations and patch-wise semantic consistency. A region-wise relational distillation is further introduced to strengthen discrimination across different semantic regions. Extensive experiments show that modeling \textit{object-centric} semantics enables SAKI to achieve SOTA performance across various open-vocabulary dense perception tasks.

\bibliography{main}

\section*{Acknowledgments}
This work was supported by the National Natural Science Foundation of China (No. 62471405,62331003,62301451), Basic Research Program of Jiangsu(BK20241814),Suzhou Basic Research Program(SYG202316)and XJTLU REF-22-01-010.

\clearpage
\appendix
\section*{Appendix: Supplementary Materials}
\newcommand{\SAKIAppendixMode}{}
\ifdefined\SAKIAppendixMode
\let\SAKIEndSupplementary\relax
\else
\documentclass[letterpaper]{article}
\usepackage[submission]{aaai2027}
\usepackage[hyphens]{url}
\usepackage{graphicx}
\urlstyle{rm}
\def\UrlFont{\rm}
\usepackage{natbib}
\usepackage{caption}
\frenchspacing

\usepackage{booktabs}
\usepackage{amsmath}
\usepackage{amssymb}
\usepackage[table]{xcolor}
\usepackage{multirow}

\pdfinfo{
/TemplateVersion (2027.1)
}

\setcounter{secnumdepth}{2} 

\def\eg{\emph{e.g.}}
\def\ie{\emph{i.e.}}
\def\cf{\emph{c.f.}}
\def\etc{\emph{etc}}
\def\vs{\emph{vs.}}
\def\wrt{w.r.t.}
\def\etal{\emph{et al.}}
\def\methodname{SAKI}
\title{Supplementary Materials}
\author{Anonymous Author(s)}
\affiliations{Anonymous Affiliation(s)}

\begin{document}

\maketitle
\newcommand{\SAKIEndSupplementary}{\bibliography{main}\end{document}}
\fi

\section*{Overview}
This supplementary material provides more details for the main manuscript, including:
\begin{itemize}
    \item Sec.~\ref{sub:additioinal exp}:~Additional experiments:
    \begin{itemize}
        \item Further validation on object-centric semantics
        \item Incorporating semantic-aware masks to existing methods
        \item Model interpolation on DeCLIP and~\methodname
        \item Setting hyper-parameters
        \item Additional ablation studies
    \end{itemize}
    \item Sec.~\ref{sup:theo}:~A detailed analysis of self-distillation CLIP fine-tuning and the effect of absenting object semantics.
    \item  Sec.~\ref{sup:cost}:~Computational Cost
    \item Sec.~\ref{sup:qualitative}:~Qualitative Comparison
\end{itemize}

\begin{table*}[!t]
    \setlength\tabcolsep{2.0pt}
    \centering
    \small
    \begin{tabular}{lccc|ccccc|c}
        \toprule[0.3mm]
        \multirow{2.5}{*}{Method} & \multicolumn{3}{c}{With a background category} & \multicolumn{5}{c}{Without background category} & \multirow{2.5}{*}{Avg} \\
        \cmidrule(lr){2-4} \cmidrule(lr){5-9}
        & VOC21  & Context60 & COCO-Obj & VOC20 & CityScape & Context59 & ADE & COCO-Stf &  \\
        \midrule
        SAKI (Ours: VFM cluster) & 63.6 & 36.3 & 37.5 & 86.9 & 33.3 & 39.9 & 22.3 & 26.2 & 43.3 \\
        SAKI (Ground-truth crop) & 63.4 (-0.2)  & 36.6 (+0.3) & 37.4 (-0.1) & 87.2 (+0.3) & 33.5 (+0.2) & 39.3 (-0.6) & 22.5 (+0.2) & 26.5 (+0.3) & 43.3 (+0.0) \\
        \bottomrule[0.3mm]
    \end{tabular}
    \caption{Performance of using ground truth as semantic crop}
\label{tab:gt-ablation}
\end{table*}

\section{Additional Experiments} \label{sub:additioinal exp}

Due to space limitations in the main manuscript, we conduct more experiments to evaluate the effectiveness of our SAKI, which are discussed below.

\subsection{Further Validation on Object-Centric Semantics}
\begin{figure}[htbp]
    \centering
    \includegraphics[width=0.98\linewidth, trim=40 180 40 130, clip]{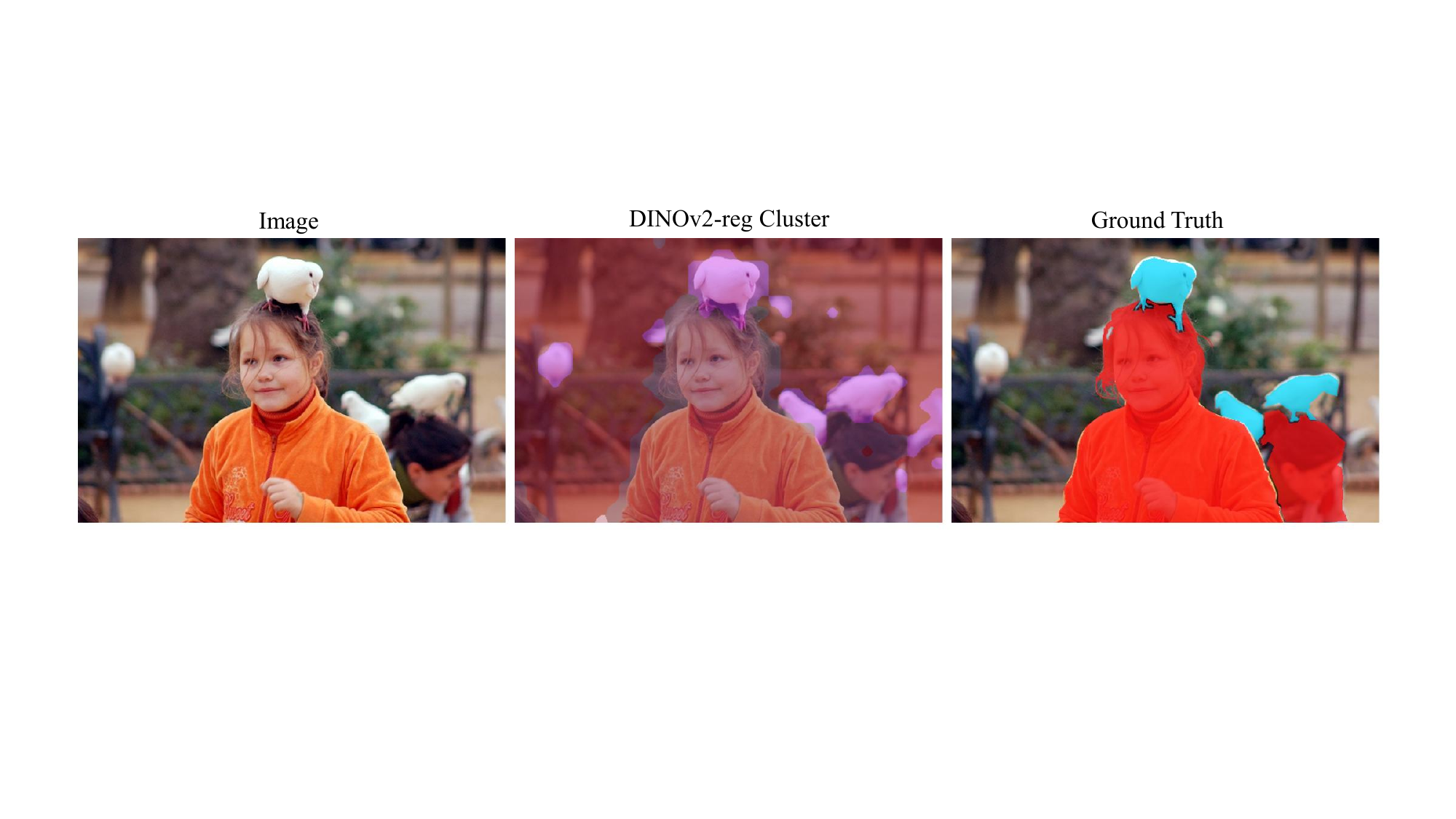}
    \caption{\textbf{Object-centric semantics in VFM clusters.} We compare the VFM-induced cluster map with the ground-truth panoptic annotation. The cluster map follows the layouts of salient objects and stuff regions, showing that VFM features encode object-level semantic grouping that can be used to construct semantic-aware distillation regions.}
    \label{fig:supp-object-centric}
\end{figure}

\noindent
\textbf{Qualitative analysis.}
We first examine whether VFM clustering can reveal object-centric semantics to support our semantic-aware mask distillation. As shown in Fig.~\ref{fig:supp-object-centric}, the VFM cluster map closely matches the ground-truth panoptic regions, grouping salient objects into coherent regions while preserving consistent layouts across large stuff areas. This correspondence shows that cluster membership captures object-level semantic organization and provides meaningful assignments for intra-region consistency and inter-region separation objectives in~\methodname.

\noindent
\textbf{Quantitative analysis.}
To test whether these unsupervised clusters provide the precisely semantical structures required by our~\methodname, we conduct an oracle experiment that uses ground-truth panoptic labels to replace the VFM clusters. 
For each image in training, patches from the same annotated label form a semantic mask. Following the standard~\methodname~process, this mask defines both the semantic crop sent to the teacher CLIP, as well as the intra-region and inter-region assignments used by the two distillation objectives. 
In other words, we only change the source of semantic masks while keeping other settings fixed. As reported in Tab.~\ref{tab:gt-ablation}, the oracle variant achieves the same average mIoU as VFM clustering (43.3), and all per-benchmark differences are within 0.6 points. 
This result supports our claim that VFM clusters can serve as a label-free proxy for object-centric semantic regions provided by ground-truth labels.

\noindent
\textbf{Representation analysis.}
While VFM clustering successfully serves as a label-free proxy for semantic regions, we next examine whether these regions improves the dense representation.
We evaluate region-level classification on box-cropped things and stuff regions from COCO Panoptic. The average Top-1 and Top-5 accuracy in Tab.~\ref{table: region classification} show that \methodname~outperforms DeCLIP~\cite{DBLP:conf/cvpr/WangCLKCT25} by \textbf{+14.9} Top-1 and \textbf{+18.9} Top-5 mAcc on thing boxes, as well as by \textbf{+3.1} Top-1 and \textbf{+4.8} Top-5 on stuff boxes. 
The results show that VFM clustering provides meaningful object-centric regions that guide CLIP toward more discriminative object-level dense features.

\begin{table}[htb]
    \centering
    \small
    \setlength\tabcolsep{3.3pt}
    \scalebox{0.80}{
    \begin{tabular}{l|cccc}
    \toprule
        \multirow{2.5}{*}{Method} & \multicolumn{2}{c}{Boxes Things} & \multicolumn{2}{c}{Boxes Stuff}  \\
        \cmidrule(lr){2-3} \cmidrule(lr){4-5}
         & Top1 & Top5 & Top1 & Top5  \\ \midrule
        CLIPSelf~\cite{DBLP:conf/iclr/WuZX0L0L24} & 21.8 & 36.5 & 13.9 & 37.3 \\ 
        DeCLIP~\cite{DBLP:conf/cvpr/WangCLKCT25} & 30.4 & 50.7 & 15.8 & 40.5 \\ 
        SAKI (Ours) & \textbf{45.3(+14.9)} & \textbf{69.6(+18.9)} & \textbf{18.9(+3.1)} & \textbf{45.3(+4.8)} \\ \bottomrule
    \end{tabular}}
    \caption{Performance of classifying region boxes on the COCO benchmark. Region boxes are obtained by cropping individual object instances from input images.}
    \label{table: region classification}
\end{table}

\subsection{Incorporating Semantic-Aware Masks to Existing Methods.}
We conduct a controlled replacement experiment to examine whether the improvement of \methodname~comes merely from replacing random crops with VFM clusters in existing self-distillation methods.
Specifically, we reproduce CLIPself~\cite{DBLP:conf/iclr/WuZX0L0L24} and DeCLIP~\cite{DBLP:conf/cvpr/WangCLKCT25} by replacing their random-crop region construction with our VFM-derived semantic-aware masks, while keeping their original distillation objectives unchanged.
This isolates the contribution of region construction from that of our cluster-aware intra- and inter-region distillation design.

\begin{table*}[!t]
    \setlength\tabcolsep{2.0pt}
    \centering
    \small
    \begin{tabular}{lccc|ccccc|c}
        \toprule[0.3mm]
        \multirow{2.5}{*}{Method} & \multicolumn{3}{c}{With a background category} & \multicolumn{5}{c}{Without background category} & \multirow{2.5}{*}{Avg} \\
        \cmidrule(lr){2-4} \cmidrule(lr){5-9}
        & VOC21  & Context60 & COCO-Obj & VOC20 & CityScape & Context59 & ADE & COCO-Stf &  \\
        \midrule
        CLIPself~\cite{DBLP:conf/iclr/WuZX0L0L24} & 44.5 & 24.2 & 25.8 & 72.4 & 17.3 & 27.6 & 14.7 & 19.3 & 30.7  \\
        CLIPself + semantic-aware masks & 44.9(+0.4) & 24.6(+0.4) & 25.5(-0.3) & 73.1(+0.7) & 17.0(-0.3) & 27.8(+0.2) & 14.2(-0.5) & 18.7(-0.6) & 30.8(+0.1)  \\
        DeCLIP~\cite{DBLP:conf/cvpr/WangCLKCT25} & 59.7 & 35.3 & 36.4 & 85.0 & 32.8 & 39.2 & 21.9 & 25.3 & 41.9 \\
        DeCLIP + semantic-aware masks & 60.4(+0.7)  & 35.5(+0.2)  & 36.2(-0.2)  & 85.5(+0.5) & 32.8(+0.0) & 38.8(-0.4) & 21.2(-0.7)  & 25.6(+0.3) & 42.0(+0.1) \\ \midrule
        SAKI (Ours) & \textbf{63.6}  & \textbf{36.3} & \textbf{37.5} & \textbf{86.9} & \textbf{33.3} & \textbf{39.9} & \textbf{22.3} & \textbf{26.2} & \textbf{43.3} \\
        \bottomrule[0.3mm]
    \end{tabular}
    \caption{Controlled replacement study on direct-feature OVSS. Values in parentheses denote the change after replacing random crops with VFM-derived semantic-aware masks while keeping the original objective of each existing method unchanged.}
\label{tab:existing-mask-replacement}
\end{table*}

As shown in Tab.~\ref{tab:existing-mask-replacement}, directly inserting semantic-aware masks into existing random-crop distillation methods yields only marginal and inconsistent gains.
These results indicate that VFM clustering alone is not sufficient to explain the performance of our \methodname.
Compared with `DeCLIP + semantic-aware masks', the full \methodname~further improves the average mIoU from 42.0 to 43.3 and consistently improves all eight evaluation settings.
The additional gains come from making the distillation objective explicitly cluster-aware: intra-region distillation transfers region-level CLIP semantics into dense tokens within each semantic-aware mask, while region-wise relational distillation aligns the VFM-induced relation structure across different regions.

\subsection{Model Interpolation}
\begin{figure}[!t]
    \centering
    \includegraphics[width=0.80\linewidth]{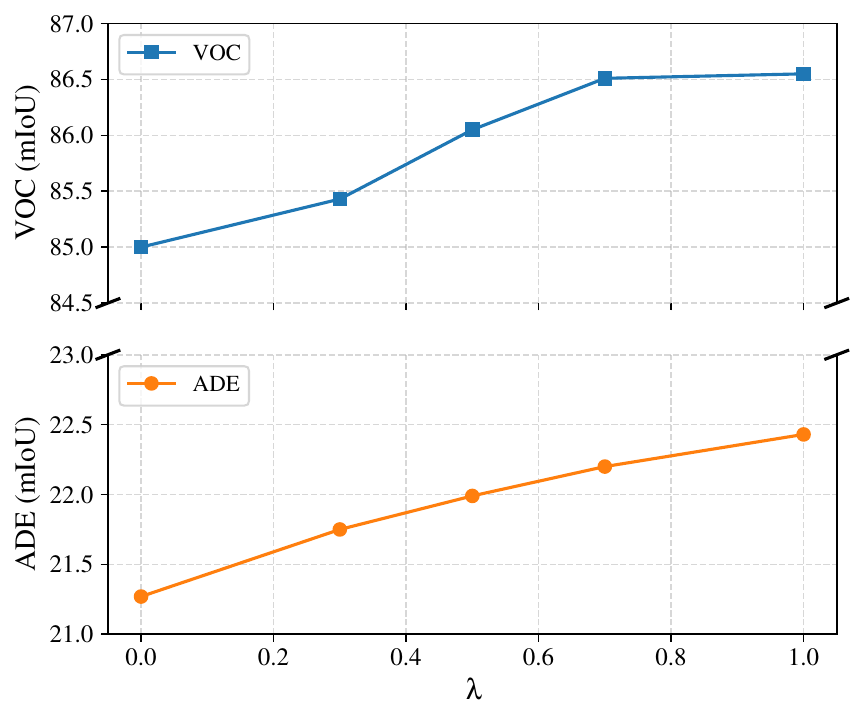}
    \caption{\textbf{Performance of linear interpolating the weight of DeCLIP~\cite{DBLP:conf/cvpr/WangCLKCT25} and~\methodname.}~The results demonstrate a consistent improvement as the interpolation weight shifts toward~\methodname.}
    \label{fig:model interpolation}
\end{figure}

To further assess the effect of object-centric semantics, we adopt a previous methodology~\cite{neyshabur2020being}, which performs OVSS evaluation on VLM features derived from a series of linearly interpolated checkpoints between DeCLIP~\cite{DBLP:conf/cvpr/WangCLKCT25} and~\methodname. The interpolation process is given in Eq.~\ref{eq: model interpolate}.
\begin{equation} \label{eq: model interpolate}
    \Theta = \lambda\Theta_{SAKI} + (1-\lambda)\Theta_{DeCLIP},
\end{equation}
where $\Theta$ denotes the model parameters and $\lambda$ is the controlling coefficient. The monotonic improvement in Fig.~\ref{fig:model interpolation}~indicates that integrating object-centric learning, introduced by our~\methodname~into the CLIP image encoder's distillation process is effective. This integration strengthens the encoder’s ability to capture object-aware semantics in its dense features, thereby leading to a better OVSS performance.

\subsection{Heuristic For Setting Hyper-Parameters}
The bias terms $b_{align}$ and $b_{sep}$ in Eq.~(6) control the strength of enforcing the CLIP dense feature correlations to follow those of the VFM features. With appropriate settings, these terms encourage the correlation matrix of semantically aligned patches, $P_{dense}^{r}(P_{dense}^{r})^{\top}$, to peak around $1$, while that of semantically separated patches, $N_{dense}^{r}(P_{dense}^{r})^{\top}$, approaches $0$. This behavior provides a practical guideline to adjust the bias values: monitoring the distribution of correlation during training can verify whether intra-cluster correlations are sufficiently reinforced and inter-cluster correlations are effectively attenuated.

\begin{figure}[!t]
    \centering
    \includegraphics[width=0.90\linewidth, trim=15 310 295 0, clip]{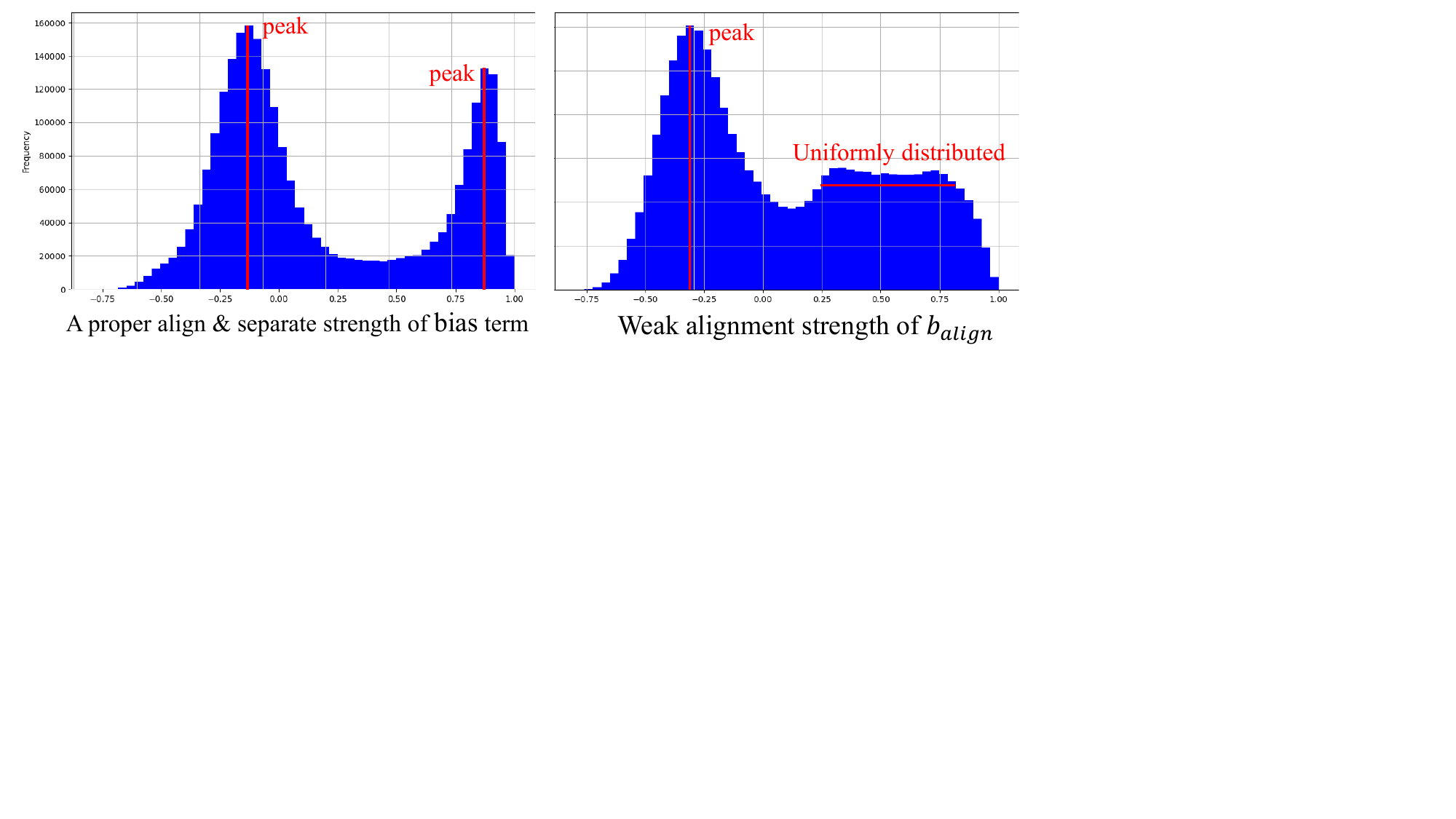}
    \caption{\textbf{Effect of bias terms.}~The setting of bias terms can be revealed by the distribution of patch-wise correlation, we utilize this to tune the hyper-parameter.}
    \label{fig:bias}
\end{figure}

Fig.~\ref{fig:bias} shows the distribution of similarity correlation. It is seen that an appropriate choice of $b_{align}$ and $b_{sep}$ yields the desired bimodal distribution (marked by red line) in the left panel of Fig.~\ref{fig:bias}, exhibited as high correlations for patches within the same cluster and low correlations for patches across clusters. In contrast, the right panel of Fig.~\ref{fig:bias} illustrates the effect of an insufficiently strong $b_{align}$, where the enforcement of within-cluster consistency becomes too weak. As a result, $P_{dense}^{r}(P_{dense}^{r})^{\top}$ collapses into a nearly uniform distribution within the interval $[0.25, 0.75]$, indicating that the model fails to form clear intra-cluster correlation peaks.

\subsection{Ablation Study}

\noindent
\textbf{Effect of various VFM backbones}.
Tab.~\ref{table: ablation VFM} summarizes the effect of different VFM backbones on \methodname's performance. We compare self-supervised and fully-supervised VFMs, including DINO and SAM, to assess which paradigm contributes better semantic coherence to SAKI. 
It's observed that DINOv2-reg surpasses other VFM backbones, 
indicating that DINOv2-reg provides more discriminative and spatially coherent dense features that better capture object-level semantics.
Moreover, even though SAM is under the fully-supervised paradigm, it performs worse than the self-supervised DINO variants, as it lacks explicit scene layout~\cite{DBLP:conf/iccv/CaronTMJMBJ21} in its dense feature.

\begin{table}[htb]
    \centering
    \small
    \setlength\tabcolsep{7.2pt}
    \begin{tabular}{ll|ccc}
    \toprule
        VFM & Arch & VOC & ADE & COCO \\ \midrule
        SAM & ViT-B & 75.4 & 18.1 & 21.2 \\ 
        DINO & ViT-B & 81.3 & 18.2 & 21.5 \\ 
        DINOv2 & ViT-B & 85.3 & 20.7 & 24.2 \\ 
        DINO-r & ViT-B & 86.9 & 22.3 & 26.2 \\ \bottomrule
    \end{tabular}
    \caption{\textbf{VFM analysis.} We evaluate the impact of different VFMs on mask generation and distillation.}
    \label{table: ablation VFM}
\end{table}
\noindent
\textbf{Component of $\mathcal{L}_{relation}$}.
To understand the contribution of each component in $\mathcal{L}_{relation}$, we conduct an ablation study in which we remove the relational alignment term $\Delta_{align}$, the relational separation term $\Delta_{sep}$, or both. As summarized in Tab.~\ref{table: ablation relation}, removing either component consistently leads to a drop in performance across all benchmarks, indicating that the two terms play complementary roles. Applying only one of the terms already yields an improvement over the baseline, but the full formulation that combines both alignment and separation achieves the best performance across all datasets, demonstrating the necessity of jointly enforcing these relational constraints.
\begin{table}[htbp]
    \setlength\tabcolsep{9.0pt}
    \begin{tabular}{cc|ccc}
    \toprule
        $\Delta_{align}$ & $\Delta_{sep}$ & VOC20 & ADE & COCO-Stf \\  \midrule
        ~&~ & 85.7 & 21.9 & 25.3 \\
        $\checkmark$ & ~ & 86.6 & 22.0 & 25.4 \\ 
        ~ & $\checkmark$ & 86.4 & 21.9 & 25.3 \\ 
        $\checkmark$ & $\checkmark$ & 86.9 & 22.3 & 26.2 \\ \bottomrule
    \end{tabular}
    \centering
    \caption{Ablation analysis of $\mathcal{L}_{relation}$.}
    \label{table: ablation relation}
\end{table}

\noindent
\textbf{Impact of clustering algorithm}
Tab.~\ref{tab:ablation cluster} further reports the performance of different clustering algorithm with various number of clusters. In the SAM setting, we select the top-$k$ largest masks for evaluation. As shown, $R=2$ fails to adequately separate distinct object concepts, leading to inferior performance. Increasing $R$ improves results by better decomposing object components and aligning with object-level semantics. Performance stabilizes when $R \geq 8$, suggesting sufficient coverage of main object concepts, while larger $n$ brings unnecessary computational overhead without noticeable gains. Therefore, we adopt $R=8$ as a balanced choice, which effectively preserves object-level semantic grouping while maintaining efficiency.

\begin{table}[ht]
    \centering
    \setlength\tabcolsep{3.5pt}
    \begin{tabular}{lcccc}
        \toprule
         Method &R=2  & R=4 & R=8 & R=16  \\
        \midrule
         KMeans & 76.4 & 86.1 & 86.9 & 86.9 \\
         DBSCAN & 71.1 & 86.3 & 86.7 & 86.8 \\
         SAM mask generator & 69.7 & 74.1 & OOM & OOM \\
    \bottomrule
    \end{tabular}
    \caption{Performance of different clustering algorithms with varying cluster amounts.}
    \label{tab:ablation cluster}
\end{table}

\begin{figure}[htbp]
    \centering
    \includegraphics[width=0.98\linewidth, trim=95 95 95 80, clip]{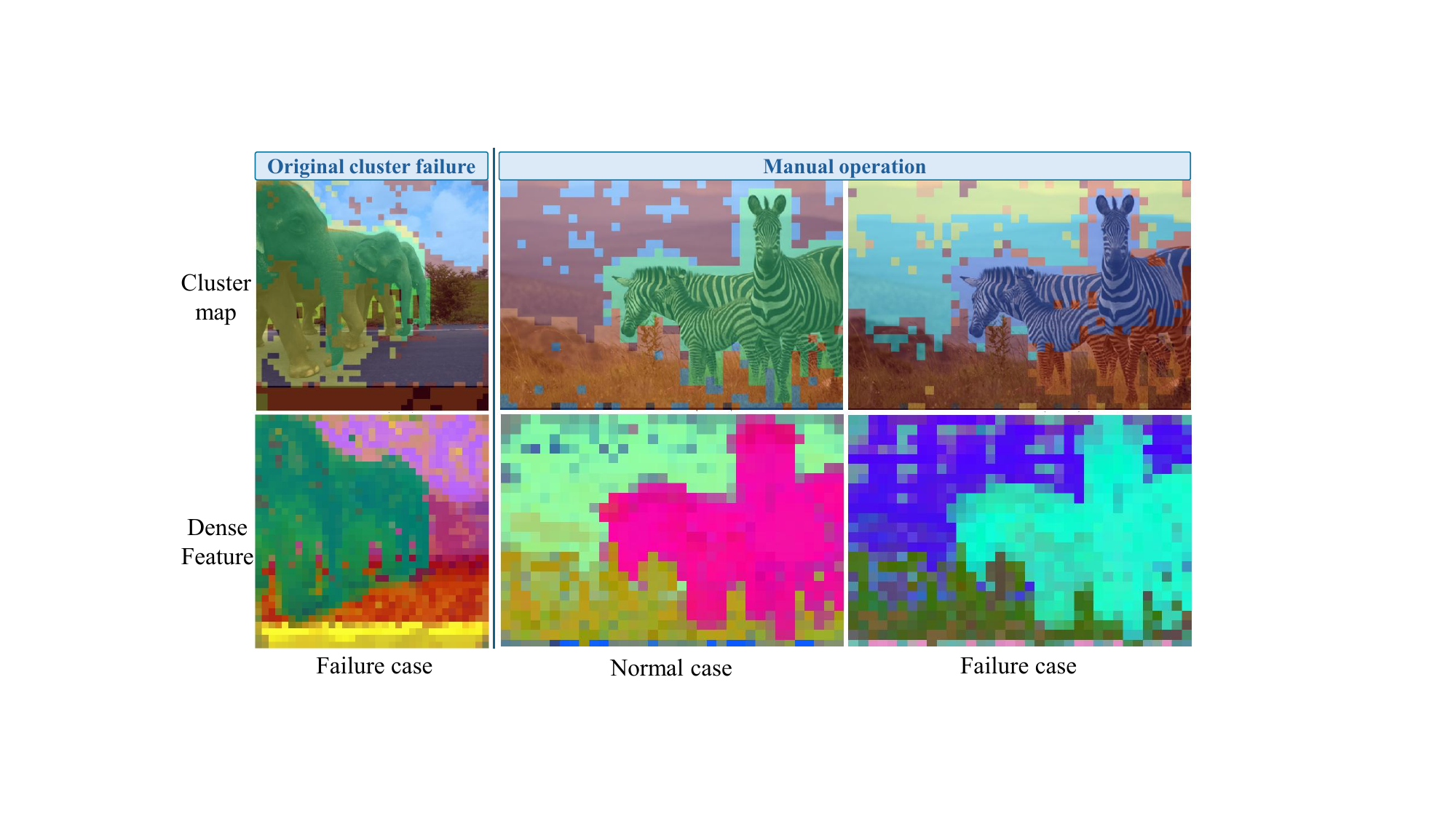}
    \caption{\textbf{Robustness to imperfect cluster assignments.} SAKI preserves coherent object-level dense representations under natural over-segmentation and controlled merge, split, and background-leakage perturbations.}
    \label{fig:cluster fail}
\end{figure}

\noindent
\textbf{Analysis of imperfect cluster assignments.} We examine how imperfect VFM cluster assignments affect the dense representations learned by SAKI. In the left column of Fig.~\ref{fig:cluster fail}, K-Means divides the \textit{elephant} into multiple regions rather than recovering it as a single cluster. The resulting features nevertheless retain a coherent object structure, suggesting that exact one-to-one correspondence between clusters and objects is not required. The remaining columns visualize the controlled cluster perturbations described in Sec.~3.3 of the main paper. Consistent with the quantitative results, merging or splitting clusters and introducing mild background leakage cause only limited degradation while preserving the principal object structure. These observations indicate that SAKI tolerates moderate cluster noise when the resulting regions retain object-level semantic grouping.

\noindent
\textbf{Number of fine-tuning layers}. We investigate how the number of fine-tuned attention blocks affects dense prediction performance. Experiments are conducted on EVA-CLIP (ViT-B/16), which consists of 12 transformer blocks. As shown in Tab.~\ref{table: ablation layer}, semantic segmentation performance improves consistently as more layers are fine-tuned. The gain becomes substantial when more than half of the encoder is updated, and the best results are obtained when all 12 blocks are fine-tuned, indicating the importance of fully adapting the CLIP image encoder for dense prediction tasks.

\begin{table}[htbp]
    \centering
    \caption{Analysis on the number of fine-tuning layers}
    \setlength\tabcolsep{7.0pt}
    \begin{tabular}{c|ccc}
    \toprule
        Fine-tuning Layers  & VOC20 & ADE & COCO-stf \\ \midrule 
        3  & 50.1 & 12.8 & 11.7 \\ 
        6  & 54.6 & 17.2 & 17.2 \\ 
        9  & 86.2 & 21.7 & 24.6 \\ 
        12  & 86.9 & 22.3 & 26.2 \\ \bottomrule
    \end{tabular}
    \label{table: ablation layer}
\end{table}

\section{Detailed Analysis} \label{sup:theo}
ViT-based~\cite{DBLP:conf/iclr/DosovitskiyB0WZ21}~CLIP~\cite{DBLP:conf/icml/RadfordKHRGASAM21} image encoder comprises a series of residual attention blocks. Let $\mathbf{Z}\in\mathbb{R}^{(n+1)\times d}$ be the input to the last self-attention block, the computation within this attention block can be expressed as:
\begin{equation}
\begin{aligned} \label{eq: attn block}
    &\mathbf{Q}=W_{q}\cdot\mathbf{Z},~\mathbf{K}=W_{k}\cdot \mathbf{Z},~\mathbf{V}=W_{v}\cdot\mathbf{Z},\\
    &\mathbf{Y}=\mathbf{Z}+\text{Proj}(\text{Softmax}(\frac{\mathbf{Q}\mathbf{K}^{\top}}{c})\mathbf{V}),\\
    &\mathbf{H} = \mathbf{Y}+\text{FFN}(\mathbf{Y}).
\end{aligned}
\end{equation}
Here, $W_{q}$, $W_{k}$, and $W_{v}$ denote the learnable projection matrices, and $c$ is a scaling constant. Layer normalization~\cite{ba2016layer} is omitted for brevity. After the final block, the [CLS] token $\mathbf{h}_{cls}=\mathbf{H}[0]\in\mathbb{R}^{1\times d}$ serves as a global representation that aggregates semantic information from all image patches, while the remaining tokens $\mathbf{H}[1:n+1]\in\mathbb{R}^{n\times d}$ correspond to spatially localized dense features.

The self-distillation objective described in Sec.~2.1 of the main paper is to minimize the distance between the [CLS] token representation and the RoI-pooled dense feature corresponding to a given image region. Formally, the [CLS] token $\mathbf{h}_{cls}$ aggregates global semantic information across all patches of the image crop, whereas the pooled dense feature $\mathbf{h}_{roi} \in \mathbb{R}^{1\times d}$ is computed by spatially sampling, bilinear interpolating, and average pooling over the local dense feature map $\mathbf{H}[1:n+1] $.

When the given image region contains various objects, the RoI encompasses multiple object-level concepts and $\mathbf{h}_{roi}$ becomes a weighted mixture of heterogeneous semantic components, formulated as:
\begin{equation}
\mathbf{h}_{roi}=\sum_{k=1}^{K}\sigma_{k}\mathbf{h}_{k},~\text{where}~\sum_{k=1}^{K}\sigma_{k}=1,
\end{equation}
where $\mathbf{h}_{k}$ represents features of distinct semantic concepts and $\sigma_k$ denotes their relative spatial proportions. In this case, enforcing alignment between $\mathbf{h}_{cls}$ and $\mathbf{h}_{roi}$ effectively minimizes $\|\mathbf{h}_{cls}-\sum_{k}\sigma_{k}\mathbf{h}_{k}\|_{F}$, which pushes the [CLS] token towards representing an averaged mixture of concepts rather than preserving their separability in the feature space. Consequently, the distilled feature space exhibits irregular, grid-like correlation pattern, which manifests fragmented and semantically inconsistent dense representations.

\section{Computational Cost} \label{sup:cost}
The computational cost comparison is reported in Tab.~\ref{table: computational cost}. SAKI introduces a moderate increase in GPU memory usage and training time due to clustering and loss computation.

\begin{table}[!ht]
\centering
\scalebox{0.78}{
\begin{tabular}{lccccc}
\hline
    Method  & GPU(MB) & Training time& VFM infer time & cluster time\\ \hline
    DeCLIP  & 16384 & 8 hours& 0.01s/batch &- \\ 
    SAKI  & 20568 & 10 hours&0.01s/batch & 0.04s/batch\\ \hline
\end{tabular}}
\caption{Computational overhead}
\label{table: computational cost}
\end{table}

\section{Qualitative Comparison} \label{sup:qualitative}
\begin{figure*}[!htbp]
\centering
\includegraphics[width=1.0\textwidth]{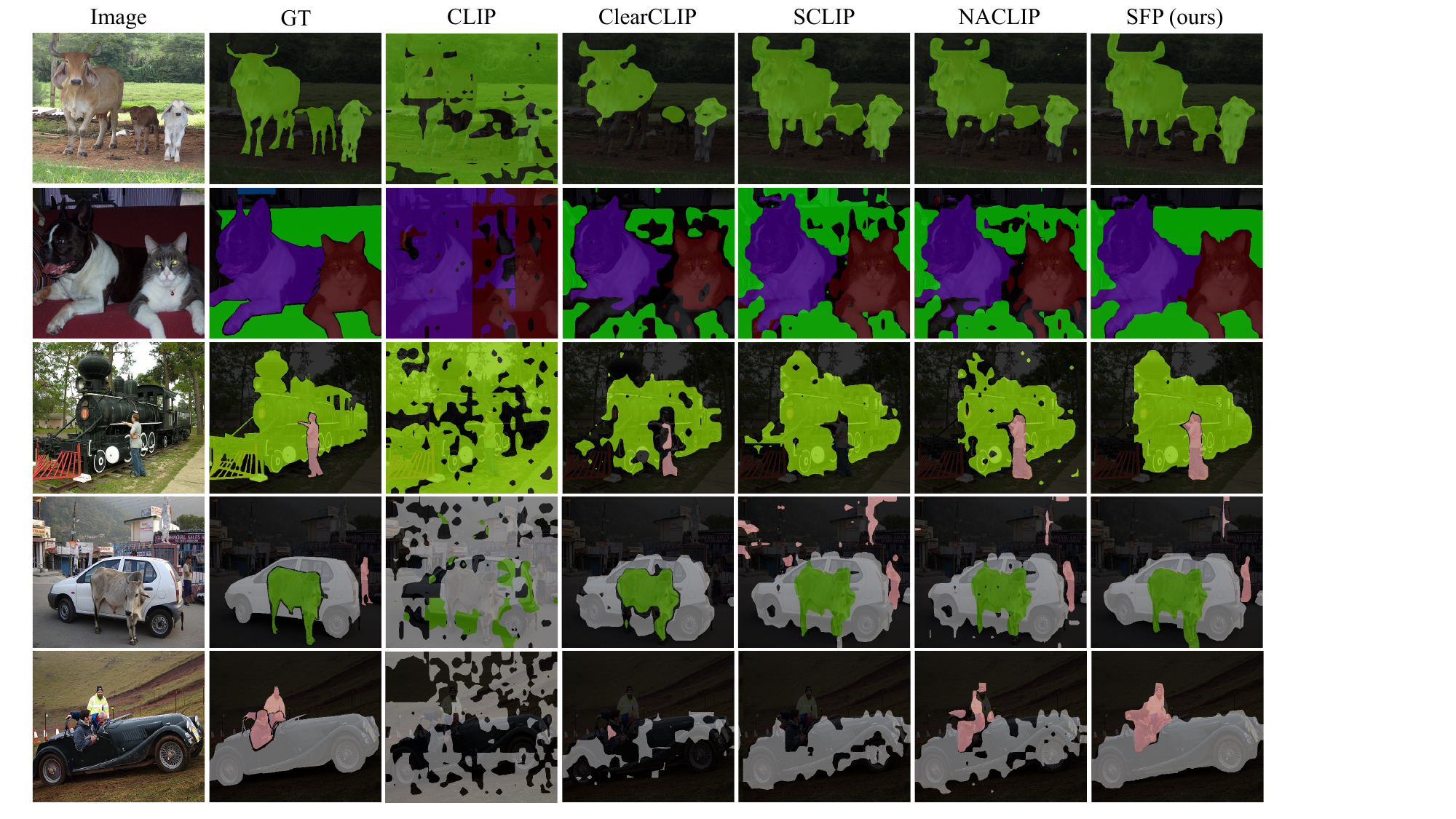}
\caption{Open-Vocabulary Segmentation Results. We compare our SAKI with CLIP~\cite{DBLP:conf/icml/RadfordKHRGASAM21}, ClearCLIP~\cite{lan2024clearclip}, SCLIP~\cite{wang2023sclip} and NACLIP~\cite{hajimiri2024pay}. Our SAKI produces much clearer and more accurate segmentation results.}
\label{fig:2}
\end{figure*}

Fig.~\ref{fig:2} presents visualizations for open-vocabulary semantic segmentation. We compare our SAKI with CLIP~\cite{DBLP:conf/icml/RadfordKHRGASAM21}, ClearCLIP~\cite{lan2024clearclip}, SCLIP~\cite{wang2023sclip} and NACLIP~\cite{hajimiri2024pay}. Specifically, as shown in the second and fifth rows of Fig.~\ref{fig:2}, our method (SAKI) generates more complete and accurate segmentation masks. In contrast, other approaches frequently suffer from misclassifications on distinct pixels, particularly leading to incomplete segmentation of the `train' class.
These results highlight that other methods often encounter inaccurate segmentation due to suboptimal feature representations. In contrast, our SAKI consistently delivers higher-quality and more precise segmentation maps than other approaches, underscoring better dense feature representations of SAKI.

\SAKIEndSupplementary

\end{document}